\documentclass{article}

\usepackage[T1]{fontenc}
\usepackage{ifxetex}
\ifxetex
  \DeclareRobustCommand{\faGithub}{{\font\faot="[FontAwesome.otf]" at 10pt\faot\char"F09B}}
\else
  \usepackage{fontawesome}
\fi
\usepackage{microtype}
\usepackage{graphicx}
\usepackage{subcaption}
\usepackage{booktabs}
\usepackage{multirow}
\usepackage{colortbl}
\usepackage{xcolor}
\usepackage{placeins}
\usepackage{hyperref}

\usepackage[preprint]{icml2026}
\input{authors}
\hypersetup{
  pdftitle={Native Sparse DeltaNet: Scaling Recurrent State via Hardware-Aligned Paging},
  pdfsubject={Preprint}
}

\usepackage{amsmath}
\usepackage{amssymb}
\usepackage{mathtools}
\usepackage{amsthm}
\usepackage[capitalize,noabbrev]{cleveref}

\theoremstyle{plain}
\newtheorem{theorem}{Theorem}[section]
\newtheorem{proposition}[theorem]{Proposition}

\theoremstyle{definition}

\theoremstyle{remark}

\newcommand{\NSD}{\textup{NSD}}
\newcommand{\Mzero}{\mathbf{M}_0}
\newcommand{\DeltaS}{\Delta\mathbf{S}}
\newcommand{\sg}{\mathrm{sg}}
\newcommand{\Diag}{\mathrm{Diag}}

\newcommand{\norm}[1]{\left\|#1\right\|}
\newcommand{\inner}[2]{\langle #1, #2 \rangle}
\newcommand{\R}{\mathbb{R}}
\newcommand{\1}{\mathbb{I}}
\definecolor{rowhl}{RGB}{234,241,249}
\newcommand{\tabstyle}{\footnotesize\renewcommand{\arraystretch}{1.08}}
\definecolor{hlblue}{RGB}{0,92,132}
\definecolor{hlteal}{RGB}{15,118,110}

\icmltitlerunning{Native Sparse DeltaNet: Scaling Recurrent State via Hardware-Aligned Paging}

\begin{document}
\lefthyphenmin=2\relax
\righthyphenmin=3\relax

\twocolumn[
  \icmltitle{{\texorpdfstring{\fontsize{14}{17}\selectfont}{}%
    Native Sparse DeltaNet: Scaling Recurrent State via Hardware-Aligned Paging}}

  \NSDauthors

  \icmlkeywords{Linear Attention, Delta Rule, Sparse Recurrent Memory, Paged Memory, Long-Context Language Models}

  \vskip 0.22in
]

\printAffiliationsAndNotice{}
\raggedbottom

\begin{abstract}
\setlength{\parskip}{3.5pt}
Linear attention compresses sequence history into a fixed-size recurrent state, enabling linear-time processing yet bounding long-context recall.
Sparse recurrent memory expands state capacity without increasing per-token computation, but row-wise addressing introduces scattered memory accesses that limit hardware efficiency.

We introduce \textbf{Native Sparse DeltaNet} (\NSD{}), a purely recurrent, linear-time architecture that organizes recurrent memory into hardware-aligned $4\text{ KiB}$ matrix pages and shares a learned within-page update direction across selected pages.
To mitigate associative interference, \NSD{} separates read-only pretrained memory from zero-decay, copy-on-write session memory and gates session updates with local prediction residuals.
We derive an exact block-sparse WY algorithm for parallel training. Our analysis predicts that doubling the number of memory rows or halving the write rate doubles the memory horizon at fixed mean write strength.

At $0.13\mathrm{B}$ and $0.4\mathrm{B}$, \NSD{} achieves the highest mean zero-shot accuracy across ten benchmarks.
At $64\text{K}$, our $1.3\mathrm{B}$ model pretrained on $4\text{K}$-token sequences raises mean RULER answer-token accuracy from $20.9\%$ to $53.0\%$ and lowers PG19 perplexity from $44.99$ to $40.52$ relative to $3{:}1$ KDA + Full GQA. In single-needle retrieval, peak GPU memory stays at $10.56\text{ GiB}$ as the sequence grows from $128\text{K}$ to $10\mathrm{M}$ tokens.
Finally, $4\text{ KiB}$-aligned paging accelerates block-sparse WY training by $5.9\times$ and enables host-resident session decoding, cutting GPU memory by up to $85\%$ while retaining over $96\%$ of GPU throughput.

\vspace{5pt plus 1fill}
\noindent\makebox[\linewidth][c]{%
  \normalsize\faGithub\hspace{0.48em}%
  \urlstyle{same}\url{https://github.com/ymxyll/NativeSparseDeltaNet}%
}\par
\vspace{5pt plus 1fill}
\end{abstract}
\newpage 

\setlength{\parskip}{3pt plus 0.5pt minus 0.5pt}
\setlength{\dbltextfloatsep}{10pt plus 2pt minus 1pt}
\setlength{\textfloatsep}{10pt plus 2pt minus 1pt}
\setlength{\dblfloatsep}{8pt plus 1pt minus 1pt}
\setlength{\floatsep}{8pt plus 1pt minus 1pt}
\setlength{\intextsep}{7pt plus 1pt minus 1pt}
\captionsetup{skip=4pt}
\setlength{\abovedisplayskip}{5pt plus 1pt minus 2pt}
\setlength{\belowdisplayskip}{5pt plus 1pt minus 2pt}
\setlength{\belowdisplayshortskip}{3pt plus 1pt minus 1pt}
\renewcommand{\dbltopfraction}{0.49}
\setlength{\jot}{2pt}

\begingroup
\clubpenalty=10000
\widowpenalty=10000
\displaywidowpenalty=10000
\brokenpenalty=500
\begingroup
\setlength{\parskip}{5pt}
\section{Introduction}
\label{sec:intro}

As large language models evolve into long-horizon agents and applications spanning codebases, documents, and multimodal workflows, retaining information over extended interactions has become essential~\citep{wu2025longmemeval,hu2026memoryagentbench,openai2026skydive,diao2026vibevideobench,chen2026vibeprevisbench}.
Yet scaling in-context memory faces a fundamental trade-off between recall capacity and bounded inference cost~\citep{arora2024simple}.

Full attention gives each token direct access to the entire prefix, but its computational cost grows quadratically with sequence length while its key--value (KV) cache grows linearly~\citep{vaswani2017attention}.
Sparse attention reduces query computation by selecting a subset of past tokens~\citep{yuan2025nsa,lu2025moba,deepseekai2025v32}, yet even when paired with KV compression~\citep{deepseekai2026v41flash}, the cache still expands with sequence length.

Linear attention instead compresses input history into a fixed-size recurrent state, enabling linear-time sequence processing and constant state storage during decoding~\citep{katharopoulos2020transformers,choromanski2021performer,peng2021random}.
Specifically, DeltaNet~\citep{yang2024deltanet} updates this state by correcting prediction errors, whereas Gated DeltaNet (GDN)~\citep{yang2025gdn} and Kimi Delta Attention (KDA)~\citep{kimiteam2025kda} introduce learned decay gates to regulate state retention.
Nevertheless, their small dense matrices limit long-context recall~\citep{arora2024zoology,wen2025rnns,arora2024jrt}.
Hybrid architectures mitigate this bottleneck by interleaving linear attention with full attention~\citep{kimiteam2025kda,qwen2025next} or sparse attention~\citep{qiu2026qwen38,zai2026glm53flash,moonshot2026k31pro,qwen2026qwen4}, yet both designs still inherit a growing KV cache.

\begin{figure*}[t]
\centering
\includegraphics[width=\textwidth]{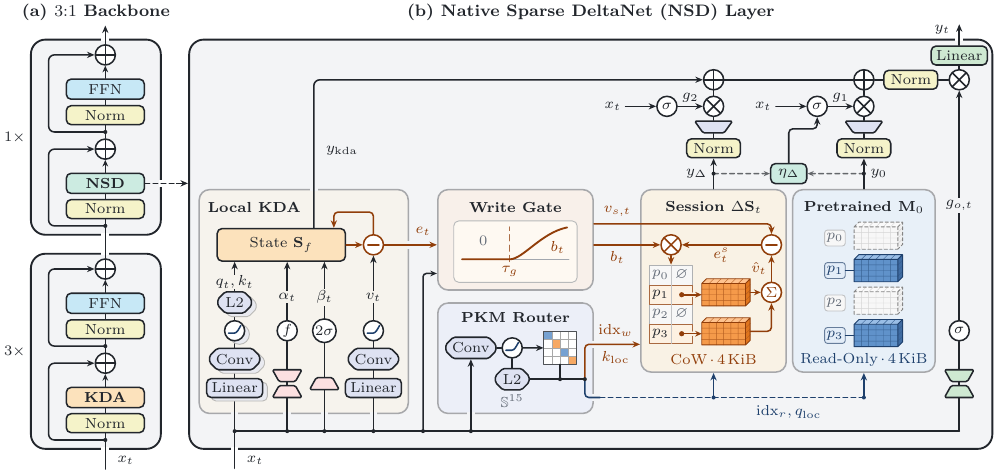}
\caption{\textbf{Native Sparse DeltaNet.}
(a) A group of three KDA layers and one \NSD{} layer repeats throughout the model.
(b) The local KDA branch supplies a prediction error to the write gate, while the product-key (PKM) router addresses shared pretrained pages ($\Mzero$) and copy-on-write session pages ($\DeltaS_t$).
Both readouts are adaptively fused with the local output.
}
\label{fig:arch}
\end{figure*}

A complementary direction expands the recurrent state itself through sparse addressing, routing each token to a small subset of memory entries to decouple state capacity from per-token computation~\citep{du2025mom,pan2026sse,xiao2026ramnet,cabannes2026sdm}.
However, replacing a growing KV cache with sparse recurrent memory faces three bottlenecks:
(i)~scattered row addressing breaks memory locality and inflates routing and parallel-training overhead, limiting practical state capacity;
(ii)~frequent token-level writes overwrite earlier associations and entangle in-context updates with pretrained knowledge, shortening the memory horizon; and
(iii)~maintaining large mutable states per request quickly exhausts GPU memory, limiting concurrent~serving.

To address these bottlenecks, we introduce \textbf{Native Sparse DeltaNet} (\NSD{}, \cref{fig:arch}), a purely recurrent, linear-time architecture that interleaves three KDA layers with one \NSD{} layer.
Within each \NSD{} layer, a local KDA branch models short-range context alongside a parallel paged-memory branch that separates a shared read-only pretrained table $\Mzero$ from a private zero-decay session table $\DeltaS_t$.
\NSD{} scales recurrent memory along three axes:

\endgroup
\begingroup
\brokenpenalty=10000
\setlength{\leftmargini}{1.4em}
\begin{itemize}\setlength{\itemsep}{2.5pt}\setlength{\parskip}{0pt}
\item \textbf{Scaling Capacity via Block-Sparse Addressing.}
Our block-sparse delta rule organizes each table into contiguous $4\text{ KiB}$ matrix pages and routes each token to a fixed number of pages, scaling total state capacity freely with page count without increasing per-token compute (\cref{sec:pdm_geom}).
A learned within-page direction distributes updates across rows, reducing routing addresses while preserving fine-grained capacity.
We further derive an exact block-sparse WY algorithm for parallel chunkwise training (\cref{sec:chunk_wy}).
\item \textbf{Scaling Horizon via Gated Dual-Table Memory.}
To extend retention without corrupting pretrained knowledge, \NSD{} keeps $\Mzero$ read-only and gates $\DeltaS_t$ writes with local KDA prediction residuals, restricting updates to unpredictable tokens (\cref{sec:surprise}).
During retrieval, both tables are read at shared page addresses and combined through norm-ratio gating that balances static priors against session evidence.
Our analysis shows that the memory horizon grows linearly with state capacity and inversely with write rate and update strength (\cref{sec:retention}).
\item \textbf{Scaling Concurrency via Disaggregated\hfill\break Session Memory.}
Disaggregating static knowledge from per-request state lets all concurrent sessions share a single GPU-resident copy of $\Mzero$ (\cref{sec:chunk_wy,sec:systems}).
Meanwhile, aligning sparse session updates to $4\text{ KiB}$ OS pages supports both lazy copy-on-write GPU allocation and direct GPU access to host-resident $\DeltaS_t$ tables without cross-page transfer waste.
\end{itemize}
\endgroup

We evaluate \NSD{} across three model scales ($0.13\mathrm{B}$, $0.4\mathrm{B}$, and $1.3\mathrm{B}$).
\NSD{} consistently outperforms the $O(T)$ KDA + SWA hybrid and $24$-layer Full Transformer++ in language modeling, zero-shot reasoning, and iso-compute scaling (\cref{sec:exp_lm,sec:scaling_laws}).
At $0.13\mathrm{B}$ and $0.4\mathrm{B}$, \NSD{} improves mean zero-shot accuracy over $3{:}1$ KDA + Full GQA by $1.62$ and $1.16$ percentage points, respectively (\cref{tab:main_results}).
At $1.3\mathrm{B}$, \NSD{} leads on PG19 at $64\text{K}$ and on RULER from $16\text{K}$ to $64\text{K}$, and streams up to $10\mathrm{M}$ tokens with a constant memory footprint (\cref{sec:exp_long}).

At the systems level, $4\text{ KiB}$ page alignment accelerates block-sparse WY training by $5.9\times$ over row-wise addressing (\cref{sec:systems}).
Paired with shared GPU $\Mzero$, offloading session tables to host memory cuts decoding GPU memory by up to $85\%$ while retaining over $96\%$ of \mbox{GPU-resident throughput.}

\section{Preliminaries}
\label{sec:prelim}

\subsection{Dense Delta Rule}
\label{sec:dense_delta}

Each head stores key--value associations in a recurrent matrix $S_t\in\R^{d_k\times d_v}$ after token $t$~\citep{ba2016using,schlag2021linear,irie2021going}.
At each step, a key $k_t\in\R^{d_k}$ specifies where to write a target value $v_t\in\R^{d_v}$, while a query $q_t\in\R^{d_k}$ retrieves an association from the updated state.

The layer first applies a decay matrix, $\widetilde S_t=D_t S_{t-1}$.
Specifically, DeltaNet uses $D_t=I$~\citep{yang2024deltanet}, Gated DeltaNet (GDN) applies a scalar decay $D_t=\alpha_t I$~\citep{yang2025gdn}, and Kimi Delta Attention (KDA) learns a channel-wise decay $D_t=\Diag(\boldsymbol{\alpha}_t)$~\citep{kimiteam2025kda}.

All three variants fit the current key--value pair by online regression~\citep{wang2025regression}.
Let $\beta_t$ denote the scalar write strength and assume $\|k_t\|_2=1$.
The reconstruction loss at step $t$ is
\[
  \mathcal L_t(S)=\tfrac12\|S^\top k_t-v_t\|_2^2 .
\]
Starting from $\widetilde S_t$, one gradient step of size $\beta_t$ gives the least-mean-squares update~\citep{widrow1960adaptive}.
Writing $e_t$ for the prediction error before correction, we obtain
\begin{equation}
\begin{aligned}
  e_t &= v_t-\widetilde S_t^\top k_t,\\
  S_t &= \widetilde S_t-\beta_t\nabla\mathcal L_t(\widetilde S_t)\\
      &= \widetilde S_t+\beta_t k_t e_t^\top,\\
  o_t &= S_t^\top q_t .
\end{aligned}
\label{eq:dense_delta}
\end{equation}
The correction has rank at most one, with column space contained in the span of $k_t$.
Since $\|k_t\|_2=1$, the residual at $k_t$ after correction is $(1-\beta_t)e_t$.
For any query $q$, the change in readout relative to the decayed state is $(S_t-\widetilde S_t)^\top q=\beta_t(q^\top k_t)e_t$.
Thus the correction leaves queries orthogonal to $k_t$ unaffected.

A dense write touches all $d_k$ rows and costs $O(d_kd_v)$ per token.
At fixed $d_v$, doubling the key dimension doubles the state size and the arithmetic cost of each dense write.

\subsection{Sparse Delta Memory}
\label{sec:sdm_bottlenecks}

Sparse Delta Memory (SDM)~\citep{cabannes2026sdm} applies the delta rule to a sparsely addressed subset of an external memory~\citep{graves2014ntm,rae2016scaling}.
Consider one memory group with a table $M_t\in\R^{N_{\mathrm{row}}\times V}$ initialized from a learned table $\Mzero$, where $V$ is the value dimension.
A product-key router~\citep{lample2019large} produces a sparse write key $a_t^{\mathrm{row}}\in\R^{N_{\mathrm{row}}}$ with support $\mathcal I_t=\operatorname{supp}(a_t^{\mathrm{row}})$ of size $W_{\mathrm{row}}\ll N_{\mathrm{row}}$.

Let $\widetilde M_t$ denote $M_{t-1}$ after applying decay $\alpha_t$ only to rows in $\mathcal I_t$.
For a target $v_t\in\R^V$, the sparse update is
\begin{equation}
 M_t=\widetilde M_t+\beta_t a_t^{\mathrm{row}}
 \big(v_t-\widetilde M_t^\top a_t^{\mathrm{row}}\big)^\top .
 \label{eq:row_update}
\end{equation}
The selected rows jointly predict one value and receive weighted copies of the same residual.
All other rows remain unchanged.
Computing the joint prediction before modifying any row makes the result independent of the row update order.

A separate sparse query $q_t^{\mathrm{row}}$ with $R_{\mathrm{row}}$ nonzero entries reads $M_t^\top q_t^{\mathrm{row}}$ from the updated table.
Its support may differ from $\mathcal I_t$, so a token can retrieve an association from rows it did not update.
After routing, writing and reading cost $O(W_{\mathrm{row}}V)$ and $O(R_{\mathrm{row}}V)$, respectively, independent of total table size.

In SDM, writing to $W_{\mathrm{row}}$ rows requires $W_{\mathrm{row}}$ independent row addresses.
Grouping $r$ contiguous rows per page reduces this count to $W_{\mathrm{row}}/r$ at the same active row budget.
Preserving the joint prediction requires specifying the relative weights of the rows within each page, motivating the structured key in \cref{sec:pdm_geom}.

\section{Native Sparse DeltaNet}
\label{sec:method}

\NSD{} combines a dense recurrent state with a large, sparsely accessed memory (\cref{fig:arch}), placing one \NSD{} layer after every three KDA layers.
Within each \NSD{} layer, a local KDA branch predicts the current value from its dense recurrent state, and its prediction residual gates writes to the sparse memory branch to retain information beyond the local context.

The sparse branch maintains two tables with an identical paged layout: a read-only pretrained table $\Mzero$ that stores associations learned during training and remains fixed at inference, and a private session table initialized at $\DeltaS_0=0$.
At each token, the layer selectively updates $\DeltaS_t$, reads both tables in parallel, and fuses their readouts with the local KDA output.

\subsection{Block-Sparse Delta Rule}
\label{sec:pdm_geom}

\begin{figure*}[t]
\centering
\includegraphics[width=\textwidth]{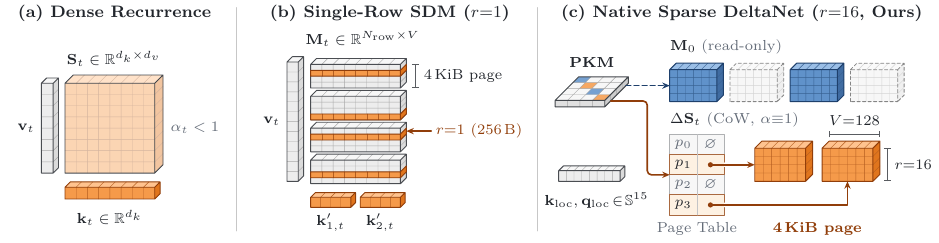}
\caption{\textbf{From dense to block-sparse updates.}
(a) A dense key updates the full state.
(b) SDM addresses individual rows.
(c) \NSD{} selects matrix pages and shares a learned direction across the selected pages.
Both sparse layouts activate the same number of rows.
}
\label{fig:paging_geom}
\end{figure*}

\paragraph{Two-level addressing.}
Each \NSD{} layer partitions its sparse memory into $G$ independent groups ($G{=}4$ by default); we describe one group below and omit its index.
We divide $Pr$ rows into $P$ blocks of $r$ contiguous rows, called \emph{pages}, where each page is a matrix in $\R^{r\times V}$ ($r{=}16, V{=}128$, or $4\text{ KiB}$ per BF16 page).
A product-key router selects $W$ write pages $p_m$ with weights $\gamma_m$, while a separate projection produces a unit within-page direction $k_{\mathrm{loc},t}\in\mathbb{S}^{r-1}\subset\R^r$ specifying the relative weights across rows inside a page.

Let $a_t\in\R^P$ have entries $a_t[p_m]=\gamma_m$ and zeros elsewhere.
With unit-normalized page weights, the block-sparse write key is the Kronecker product
\begin{equation}
 z_t=a_t\otimes k_{\mathrm{loc},t}\in\R^{Pr},
 \qquad z_t[p_m]=\gamma_m k_{\mathrm{loc},t} .
 \label{eq:structured_key}
\end{equation}
On page $p_m$, row $i$ receives weight $\gamma_m k_{\mathrm{loc},t}[i]$.
Thus, the router selects whole pages, while the learned direction $k_{\mathrm{loc},t}$ distributes the update across rows and is shared across all pages selected for the same token and group (\cref{fig:paging_geom}).

\paragraph{Shared-residual delta update.}
Stacking the pages gives $\DeltaS_{t-1}\in\R^{Pr\times V}$.
Given a target $v_{s,t}\in\R^V$ and write strength $b_t$, the selected pages jointly predict the target before any page changes, and every selected page then receives a correction driven by the shared residual $e^s_t=v_{s,t}-\hat v_t$:
\begin{align}
 \hat v_t &= \DeltaS_{t-1}^\top z_t
 = \sum_{m=1}^W \gamma_m\DeltaS_{t-1}[p_m]^\top k_{\mathrm{loc},t} ,
 \label{eq:joint_prediction}\\
 \DeltaS_t &= \DeltaS_{t-1}+b_t z_t(e^s_t)^\top .
 \label{eq:pdm_update}
\end{align}
Only the $W$ selected pages change, each by $b_t\gamma_m k_{\mathrm{loc},t}(e^s_t)^\top$, with no explicit decay on $\DeltaS_t$.
For $r=1$ and $k_{\mathrm{loc},t}=1$, this update recovers \eqref{eq:row_update} at $\alpha_t=1$ with matched weights and step size.

\paragraph{Within-page subspace and write crosstalk.}
Grouping $r$ rows under one page address does not force colliding writes to overwrite one another.
For any block-sparse read query $c\otimes q_{\mathrm{loc}}$ (page weights $c\in\R^P$, unit direction $q_{\mathrm{loc}}\in\R^r$), the update in \eqref{eq:pdm_update} shifts its readout $\DeltaS_t^\top(c\otimes q_{\mathrm{loc}})$ by
\begin{equation}
 \delta y=b_t
 \underbrace{(c^\top a_t)}_{\text{page overlap}}
 \underbrace{(q_{\mathrm{loc}}^\top k_{\mathrm{loc},t})}_{\text{directional alignment}}
 e^s_t .
 \label{eq:direct_effect}
\end{equation}
Perturbing an existing memory therefore requires both selecting overlapping pages and aligning within the page: even when multiple tokens route to the same page, orthogonal local directions ($q_{\mathrm{loc}}^\top k_{\mathrm{loc},t}=0$) coexist without crosstalk, supporting up to $r$ orthogonal slots per page.

\subsection{Selective Memory Updates and Retrieval}
\label{sec:surprise}

To limit interference, \NSD{} separates write admission from associative correction using two prediction errors: the local KDA residual governs write activation, whereas the session prediction error specifies the update applied to the selected pages.

\paragraph{Residual-gated writing.}
For each group $g$, we project a damped version of the local prediction error $e_t$ in \eqref{eq:dense_delta}, whose magnitude reflects how poorly local context predicts the current value, and combine its standardized norm with a learned score of $x_t$ to obtain $s_{g,t}$.
The write gate is
\begin{equation}
 g_{w,g,t}=\mathrm{ReLU}\!\left(
 2\sigma\!\left((s_{g,t}-\tau_g)/\theta\right)-1\right).
 \label{eq:relu_surprise}
\end{equation}
Here $\sigma$ is the sigmoid and $\theta$ controls the transition width.
The effective step size in \eqref{eq:pdm_update} is $b_{g,t}=1.6\,\sigma((W_\beta x_t)_g)\,g_{w,g,t}$.
When $s_{g,t}\le\tau_g$, the group reads without writing.
During training, we adapt $\tau_g$ to match a target write rate $\kappa$ ($\kappa{=}20\%$ by default)~\citep{wang2024auxlossfree} and freeze $\tau_g$ at inference, so each write decision depends only on the current prefix.

We add the projected local residual to a projection of $x_t$ to form the target $v_{s,t}$ (\cref{app:details}).
A fact that recurs after a long interval incurs a large local prediction error and opens the write gate.
If the session table already predicts its value, the session residual $e^s_t$ is small and induces a negligible update.

\begin{table*}[t]
\caption{\textbf{Asymptotic complexity and memory-access profile across sequence architectures.} Illustrated for $24\mathrm{L}$, $1.3\mathrm{B}$; $T$: sequence length; $B_{\mathrm{idx}} \ge 1, K_{\mathrm{sel}}$: sparse-attention indexing granularity and selected KV budget.}
\label{tab:complexity}
\vspace{2pt}
\begin{center}
\tabstyle
\setlength{\tabcolsep}{3.2pt}
\resizebox{\textwidth}{!}{%
\begin{tabular}{lcccc}
\toprule
Architecture & Prefill / Train & Decode Step & State / Cache Growth & Memory Access per Token \\
\midrule
Full Transformer ($24\mathrm{L}$ GQA) & $O(T^2)$ & $O(T)$ & $O(T)$ & Full KV cache across all $24$ layers \\
KDA + Full GQA ($3{:}1$) & $O(T^2)$ & $O(T)$ & $O(T)$ & $18$ dense KDA states + $6$-layer KV scan \\
Sparse Attn (NSA / MoBA / DSA) & $O(T^2 / B_{\mathrm{idx}} + T K_{\mathrm{sel}})$ & $O(T / B_{\mathrm{idx}} + K_{\mathrm{sel}})$ & $O(T)$ & Indexer keys + $K_{\mathrm{sel}}$ selected KV entries \\
Sliding-Window Softmax (SWA-$w$) & $O(T w)$ & $O(w)$ & $O(w)$ & Last $w$ tokens' KV vectors \\
Dense Recurrence (GDN / KDA) & $O(T)$ & $O(1)$ & $O(1)$ (${\sim}12\text{ MiB}$) & Fixed per-head matrix state \\
SDM~\citep{cabannes2026sdm} ($r{=}1, W_{\mathrm{row}}{=}64$) & $O(T)$ & $O(1)$ & $O(1)$ (mutable table) & $64$ scattered $256\text{ B}$ rows per group \\
\rowcolor{rowhl}
\textbf{\NSD{} (Ours, $r{=}16, W{=}R{=}4$)} & \textbf{$O(T)$} & \textbf{$O(1)$} & \textbf{$O(1)$ (CoW pages)} & \textbf{$4$ selected $4\text{ KiB}$ pages/table/group} \\
\bottomrule
\end{tabular}}
\end{center}
\vspace{-2pt}
\end{table*}

\paragraph{Adaptive readout fusion.}
A session may temporarily override an association learned during pretraining.
Keeping the two tables separate preserves the original association when the session ends.
After the gated write, the router's read weights $\rho_n$ and unit query $q_{\mathrm{loc},t}\in\R^r$ retrieve both sources at the same $R$ addresses $p'_n$, which may differ from the write addresses:
\begin{equation}
 y_t(M)=\sum_{n=1}^R\rho_n M[p'_n]^\top q_{\mathrm{loc},t} ,
 \quad M\in\{\Mzero,\DeltaS_t\}.
 \label{eq:co_read}
\end{equation}
We concatenate the groups within each stream, then normalize and project the two streams separately to obtain $u_{0,t}$ and $u_{\Delta,t}$.
Two gates combine them with the local output,
\begin{equation}
 \tilde{y}_t=y_{\mathrm{kda},t}
  +g_{1,t}\odot u_{0,t}+g_{2,t}\odot u_{\Delta,t}.
 \label{eq:overlay_fusion}
\end{equation}
Both gates are conditioned on $x_t$, while $g_{1,t}$ additionally incorporates the pre-normalization readout norm ratio to attenuate $\Mzero$ as session evidence accumulates.
Finally, $\tilde{y}_t$ passes through gated RMS normalization and an output projection to produce the layer output $y_t$ (\cref{app:details}).

\subsection{Scaling the Memory Horizon}
\label{sec:retention}

Equation~\eqref{eq:direct_effect} describes the effect of one write.
To quantify how long its influence persists, we compare two session trajectories that differ by $\delta S_0$ immediately after that write while sharing all subsequent keys, targets, and write strengths.
Subtracting the updates in \eqref{eq:pdm_update} gives
\begin{equation}
 \delta S_t=(I-b_t z_t z_t^\top)\delta S_{t-1}.
 \label{eq:memory_interference}
\end{equation}
Each subsequent write modifies only the component of the difference along $z_t$.
Repeated writes in similar directions therefore attenuate an earlier update even in the absence of explicit decay.

We model active writes to a group as a Poisson process of rate $\kappa$ per token.
Assume that the key and strength pairs are independent and identically distributed across writes, with mean strength $\bar b$.
Under the isotropic approximation $\mathbb E[b_t z_t z_t^\top\mid b_t>0]\approx\bar b I/(Pr)$, the expected difference after $T$ tokens is (\cref{app:horizon_proof})
\begin{equation}
 \mathbb E[\delta S_T]\approx e^{-T/\tau_{\mathrm{mem}}}\delta S_0,
 \qquad \tau_{\mathrm{mem}}=\frac{Pr}{\bar b\kappa}.
 \label{eq:mean_retention}
\end{equation}
The expected effect of a write falls to $1/e$ of its initial value after $\tau_{\mathrm{mem}}$ tokens.
At fixed mean write strength, doubling the number of rows or halving the write rate doubles this timescale.
Page size determines how rows are accessed, while row count and write frequency govern \mbox{retention in}~\eqref{eq:mean_retention}.

\begin{table*}[!t]
\caption{\textbf{Language modeling and zero-shot reasoning.} We report perplexity on FineWeb-Edu and LAMBADA and mean accuracy over ten tasks. Bold and underline mark the best and second-best scores at each scale. Parameter counts are in billions.}
\label{tab:main_results}
\begin{center}
\tabstyle
\setlength{\tabcolsep}{2.4pt}
\resizebox{\textwidth}{!}{%
\begin{tabular}{lcc|cc|cccccccccc|c}
\toprule
Model & Complex. & Active / Total & FW 4K & LMB. & LMB. & PIQA & Hella. & Wino. & ARC-e & ARC-c & BoolQ & SciQ & OBQA & COPA & \textbf{Avg.} \\
& & Params & ppl $\downarrow$ & ppl $\downarrow$ & acc $\uparrow$ & acc\_n $\uparrow$ & acc\_n $\uparrow$ & acc $\uparrow$ & acc\_n $\uparrow$ & acc\_n $\uparrow$ & acc $\uparrow$ & acc\_n $\uparrow$ & acc\_n $\uparrow$ & acc $\uparrow$ & $\uparrow$ \\
\midrule
\multicolumn{16}{l}{\textit{$0.13\mathrm{B}$ Scale ($12\mathrm{L}, d{=}768$, $4.65\mathrm{B}$ valid tokens)}} \\
\midrule
$3{:}1$ KDA + SWA-256 & $O(T)$ & 0.13B / 0.13B & 19.31 & \underline{27.94} & \textbf{26.3} & \textbf{63.1} & \underline{32.6} & \underline{50.7} & 46.5 & \textbf{25.7} & 55.3 & 68.6 & \textbf{33.2} & \underline{59.0} & 46.10 \\
$3{:}1$ KDA + Full GQA & $O(T^2)$ & 0.13B / 0.13B & \underline{18.46} & 28.10 & 25.1 & 63.0 & 32.5 & 49.8 & \underline{46.8} & \underline{25.3} & \underline{60.9} & \underline{71.3} & 31.6 & 58.0 & \underline{46.42} \\
\rowcolor{rowhl}
\textbf{\NSD{} ($384\text{ MiB}$)} & $O(T)$ & 0.13B / 0.33B & \textbf{18.25} & \textbf{23.95} & \underline{26.1} & 63.0 & \textbf{33.5} & \textbf{51.1} & \textbf{47.0} & 24.8 & \textbf{61.5} & \textbf{71.8} & \underline{32.6} & \textbf{69.0} & \textbf{48.04} \\
\midrule
\multicolumn{16}{l}{\textit{$0.4\mathrm{B}$ Scale ($24\mathrm{L}, d{=}1{,}024$, $8.77\mathrm{B}$ valid tokens)}} \\
\midrule
$3{:}1$ KDA + SWA-256 & $O(T)$ & 0.4B / 0.4B & 14.40 & \underline{14.18} & 32.4 & \underline{66.3} & 40.3 & \underline{52.3} & \underline{52.8} & 27.9 & 59.1 & \underline{76.9} & \underline{32.4} & 63.0 & 50.35 \\
$3{:}1$ KDA + Full GQA & $O(T^2)$ & 0.4B / 0.4B & \textbf{13.90} & 14.66 & \underline{33.0} & 66.1 & \underline{40.8} & \textbf{53.0} & 51.5 & 27.9 & \textbf{61.3} & 75.2 & 32.0 & \underline{68.0} & \underline{50.88} \\
\rowcolor{rowhl}
\textbf{\NSD{} ($768\text{ MiB}$)} & $O(T)$ & 0.4B / 0.8B & \textbf{13.90} & \textbf{12.36} & \textbf{34.5} & \textbf{66.6} & \textbf{41.2} & 51.8 & \textbf{53.8} & \textbf{29.8} & \underline{61.1} & \textbf{78.6} & \textbf{34.0} & \textbf{69.0} & \textbf{52.04} \\
\midrule
\multicolumn{16}{l}{\textit{$1.3\mathrm{B}$ Scale ($24\mathrm{L}, d{=}2{,}048$, $30.0\mathrm{B}$ valid tokens)}} \\
\midrule
Full Transformer++ & $O(T^2)$ & 1.2B / 1.2B & 10.51 & 7.55 & 44.3 & 72.0 & 53.1 & 54.2 & 63.9 & 34.0 & \underline{58.9} & 83.9 & 37.0 & \underline{75.0} & 57.63 \\
$3{:}1$ KDA + Full GQA & $O(T^2)$ & 1.3B / 1.3B & \textbf{10.01} & \textbf{6.55} & \textbf{47.6} & 72.0 & \underline{55.7} & \underline{56.7} & \textbf{64.9} & \underline{35.3} & \textbf{60.4} & \textbf{86.5} & \textbf{39.4} & \textbf{76.0} & \textbf{59.44} \\
\rowcolor{rowhl}
\textbf{\NSD{} ($1.5\text{ GiB}$)} & $O(T)$ & 1.4B / 2.2B & \underline{10.04} & \underline{6.56} & \underline{45.7} & \textbf{72.3} & \textbf{56.0} & \textbf{58.3} & \textbf{64.9} & \textbf{36.4} & 57.7 & \underline{85.6} & \underline{38.0} & 74.0 & \underline{58.87} \\
\bottomrule
\end{tabular}}
\end{center}
\end{table*}

\subsection{Hardware-Efficient Training and Inference}
\label{sec:chunk_wy}

\paragraph{Memory layout.}
After routing, a write touches $Wr$ rows and costs $O(WrV)$ operations, independent of $P$.
For a fixed row budget, increasing $r$ reduces the number of independent addresses from $Wr$ to $W$.
For example, 64 BF16 rows of width 128 contain $16\text{ KiB}$ in either layout.
With $r=16$, the same payload occupies four contiguous blocks of $4\text{ KiB}$ each, matching the base page size on x86 Linux~\citep{linux_mm_pagetables}.

Under whole-page transfers, a scattered layout often fetches unused rows alongside selected ones; aligning each matrix with a full page confines every transfer strictly to the selected rows.

\paragraph{Block-sparse WY parallelization.}
Within a training chunk, each write prediction depends on earlier corrections, which the WY formulation~\citep{bischof1987wy,schreiber1989storage,yang2024deltanet,cabannes2026sdm} expresses through pairwise inner products of write keys.
By \eqref{eq:structured_key}, these inner products factorize as
\begin{equation}
 \inner{z_t}{z_s}=\inner{a_t}{a_s}\,\inner{k_{\mathrm{loc},t}}{k_{\mathrm{loc},s}}.
 \label{eq:page_factor}
\end{equation}
Specifically, we compute the first factor by matching selected page indices and the second via an $r$-dimensional dot product, avoiding materialization of $Pr$-dimensional keys.
Only active writes enter the triangular solve for the corrections, whereas every token retains its readout---including tokens that skip writing.
Because each read includes the current correction and each write prediction uses only earlier ones, the parallel and sequential formulations yield algebraically identical readouts and final states (\cref{prop:wy_equiv}).

\paragraph{Streaming and concurrent inference.}
During long-context streaming, recurrent states and convolution histories carry across blocks, keeping state storage constant as the sequence grows (\cref{tab:complexity}).
Across concurrent requests, sessions share $\Mzero$ on the GPU while maintaining private $\DeltaS_t$ tables whose GPU pages are allocated on first write~\citep{kwon2023pagedattention}.

Alternatively, session tables can reside in pinned host memory, where the GPU reads and updates selected pages directly through unified virtual addressing~\citep{nvidia2026uva} (\cref{alg:decode}).

\begin{table*}[!t]
\centering
\caption{\textbf{Extrapolation from 4K pretraining.} We report PG19 perplexity at 64K and mean teacher-forced answer-token accuracy across six RULER tasks. Bold and underline mark the best and second-best results at each scale. See \cref{tab:grid_long} for individual tasks.}
\label{tab:long_results}
\tabstyle
\setlength{\tabcolsep}{22.1pt}
\resizebox{\textwidth}{!}{%
\begin{tabular}{llrrrrrr}
\toprule
Scale & Model & PG19-64K & \multicolumn{5}{c}{RULER answer-token accuracy (\%) $\uparrow$} \\
\cmidrule(l){4-8}
 & & PPL $\downarrow$ & 4K & 8K & 16K & 32K & 64K \\
\midrule
0.4B & $3{:}1$ KDA + SWA-256 & 77.23 & 22.6 & 17.9 & 16.5 & 17.6 & 17.1 \\
 & $3{:}1$ KDA + Full GQA & \textbf{69.12} & \textbf{84.6} & \textbf{71.5} & \textbf{44.4} & \underline{26.2} & \underline{20.2} \\
\rowcolor{rowhl}
 & \textbf{\NSD{} ($768\text{ MiB}$)} & \underline{74.11} & \underline{45.6} & \underline{38.9} & \underline{35.6} & \textbf{27.5} & \textbf{25.6} \\
\midrule
1.3B & Full Transformer++ & 111.68 & \underline{87.2} & \underline{59.6} & 31.2 & 12.2 & 6.1 \\
 & $3{:}1$ KDA + Full GQA & \underline{44.99} & \textbf{94.9} & \textbf{80.0} & \underline{45.6} & \underline{28.9} & \underline{20.9} \\
\rowcolor{rowhl}
 & \textbf{\NSD{} ($1.5\text{ GiB}$)} & \textbf{40.52} & 55.7 & 52.7 & \textbf{57.5} & \textbf{58.2} & \textbf{53.0} \\
\bottomrule
\end{tabular}}
\end{table*}

\section{Experiments}
\label{sec:exp}

We examine how replacing attention layers with paged recurrent memory affects language modeling and long-context extrapolation. We then study capacity and write-rate scaling alongside training and inference system efficiency.

\subsection{Experimental Setup}
\label{sec:exp_setup}

We pretrain models at three scales on FineWeb-Edu~\citep{penedo2024fineweb} with a 4K context window. Within each scale, we match model depth, hidden and feed-forward dimensions, and training tokens. All runs follow the same data order and optimization schedule (\cref{tab:app_hparams}).

\begin{samepage}
In each group of four layers, we keep the first three KDA layers and vary the fourth. Full grouped-query attention (GQA)~\citep{ainslie2023gqa} retains keys and values for the entire prefix. Sliding-window attention (SWA)~\citep{beltagy2020longformer,jiang2023mistral} keeps the most recent 256 tokens. \NSD{} instead updates a table of fixed capacity. We compare all three designs at the two smaller scales. At $1.3\mathrm{B}$, we compare \NSD{} with \mbox{KDA + Full GQA} and a Transformer++ using full attention~throughout.

\end{samepage}

We report both active per-token and total parameter counts in \cref{tab:main_results}, with a full breakdown in \cref{tab:app_params}.

\begin{figure*}[!t]
\centering
\includegraphics[width=\textwidth]{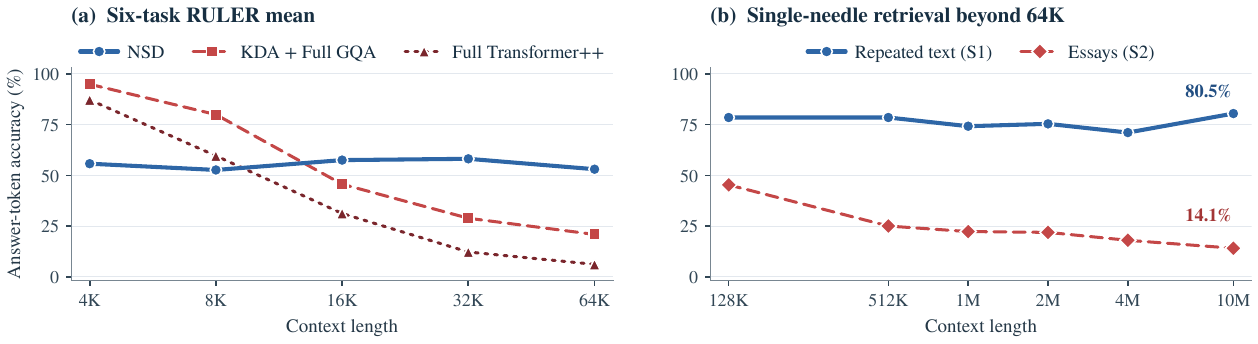}\par
\vspace{2pt}
\caption{\textbf{Length extrapolation at $1.3\mathrm{B}$.} (a) Mean answer-token accuracy across six RULER tasks from 4K to 64K. (b) Single-needle retrieval from 128K to 10M tokens across two haystack types.}
\label{fig:zeroshot_10m}
\vspace{-2pt}
\end{figure*}

\subsection{Language Modeling and Zero-Shot Reasoning}
\label{sec:exp_lm}

We first evaluate language modeling on held-out FineWeb-Edu, discourse-level prediction on LAMBADA~\citep{paperno2016lambada}, and zero-shot reasoning across ten standard benchmarks (\cref{tab:main_results}).

At $0.13\mathrm{B}$ and $0.4\mathrm{B}$, \NSD{} achieves the lowest LAMBADA perplexity and highest mean zero-shot accuracy.
At $1.3\mathrm{B}$, \NSD{} outperforms Full Transformer++ on both perplexity measures and mean zero-shot accuracy.
For \NSD{} and $3{:}1$ KDA + Full GQA, respectively, FineWeb-Edu perplexity is $10.04$ vs.\ $10.01$, LAMBADA perplexity is $6.56$ vs.\ $6.55$, and mean zero-shot accuracy is $58.87\%$ vs.\ $59.44\%$.

\subsection{Length Extrapolation}
\label{sec:exp_long}

To isolate length extrapolation~\citep{press2022alibi}, we evaluate the same 4K checkpoints on progressively longer inputs without further training.

\paragraph{Long documents.}
We measure perplexity on 64K passages from PG19~\citep{rae2020compressive,sun2021longrange} to assess prediction over continuous prose (\cref{tab:long_results}). At $0.4\mathrm{B}$, \NSD{} improves over KDA + SWA ($74.11$ vs.\ $77.23$), while KDA + Full GQA achieves $69.12$. Scaling to $1.3\mathrm{B}$ reverses this ordering: \NSD{} achieves the lowest PG19-64K perplexity ($40.52$), outperforming both KDA + Full GQA ($44.99$) and Full Transformer++ ($111.68$).

\paragraph{Retrieval across lengths.}
We use six RULER tasks~\citep{hsieh2024ruler} to evaluate retrieval from long prefixes under teacher-forced answer-token scoring.
Full-attention baselines degrade sharply beyond the $4\text{K}$ training window, whereas \NSD{} sustains retrieval as context grows, overtaking KDA + Full GQA from $32\text{K}$ onward at $0.4\mathrm{B}$ and from $16\text{K}$ onward at $1.3\mathrm{B}$ (\cref{tab:long_results}).

At $1.3\mathrm{B}$, \NSD{} retains $53.0\%$ mean accuracy at $64\text{K}$ ($55.7\%$ at $4\text{K}$), whereas KDA + Full GQA falls from $94.9\%$ to $20.9\%$ and Full Transformer++ drops from $87.2\%$ to $6.1\%$ (\cref{fig:zeroshot_10m}(a)).
At $64\text{K}$, \NSD{} more than doubles the mean accuracy of KDA + Full GQA and reaches $80.9\%$ on single-needle retrieval (\cref{tab:grid_long}).

\paragraph{Streaming to ten million tokens.}
We extend two single-needle tasks~\citep{kamradt2023niah,hsieh2024ruler} from 128K to 10M tokens with the same $1.3\mathrm{B}$ \NSD{} checkpoint. Peak GPU memory remains constant at 10.56 GiB across the entire range (\cref{fig:zeroshot_10m}(b)). On repeated-sentence haystacks, answer-token accuracy holds steady from $78.5\%$ at 128K to $80.5\%$ at 10M, whereas on diverse essay haystacks it declines from $45.3\%$ to $14.1\%$.

Notably, the model writes more often on repeated text than on essays ($50\%\text{--}51\%$ vs.\ $29\%\text{--}35\%$), yet sustains much higher recall. Whereas \cref{eq:mean_retention} averages over isotropic writes, \cref{eq:direct_effect,eq:memory_interference} show that how strongly a subsequent write perturbs a stored association depends on both page overlap and within-page directional alignment. Diverse essay prose activates a broader span of routing pages and local directions than repetitive filler, inducing stronger cumulative interference with the target key despite a lower aggregate write rate.

\begin{figure*}[t]
\centering
\includegraphics[width=\textwidth]{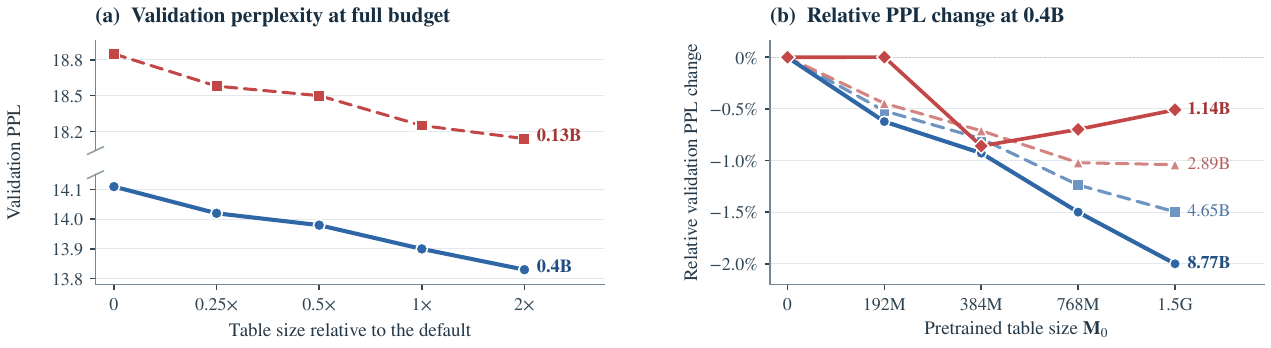}
\caption{\textbf{Scaling pretrained memory.} (a) Validation perplexity on FineWeb-Edu at each backbone's full training budget (default table sizes: 384 MiB at $0.13\mathrm{B}$ and 768~MiB~at~$0.4\mathrm{B}$). (b) Relative validation perplexity change versus $\Mzero{=}0$ on the $0.4\mathrm{B}$ backbone across training token budgets ($1.14\mathrm{B}$--$4.65\mathrm{B}$ use WSD cooldowns; $8.77\mathrm{B}$ uses cosine decay).}
\label{fig:capacity}
\end{figure*}

\subsection{Scaling Recurrent Memory}
\label{sec:scaling_laws}

The two tables in \NSD{} acquire information at different times. Pretraining learns associations shared across documents in $\Mzero$. During inference, $\DeltaS_t$ records associations from the current sequence. We first isolate the contribution of $\Mzero$ at fixed session capacity, and then analyze how memory capacity scales with the training token budget.

\paragraph{Role of pretrained memory.}
We compare two $0.4\mathrm{B}$ models with the same $384\text{ MiB}$ session capacity.
Adding a $384\text{ MiB}$ pretrained table $\Mzero$ lowers FineWeb-Edu perplexity from $14.11$ to $13.98$, reduces zero-shot PG19-64K perplexity from $70.71$ to $70.38$, and raises mean zero-shot accuracy from $50.27\%$ to $51.80\%$ (\cref{tab:grid_lm,tab:grid_long}).

These results reflect a clear division of labor between the two tables.
Pretrained associations in $\Mzero$ capture cross-document linguistic and factual structure, directly improving natural-text prediction, continuous long-book modeling, and zero-shot reasoning.
Conversely, synthetic RULER tasks test pure in-context key--value binding: at $0.4\mathrm{B}$, every \NSD{} capacity ($25.6\%$--$43.4\%$) outperforms KDA + Full GQA ($20.2\%$), and the zero-decay session table $\DeltaS_t$ alone ($\Mzero{=}0$) reaches $43.4\%$ at $64\text{K}$, confirming that long-range associative recall is driven by session memory.
At $1.3\mathrm{B}$, combining both tables ($1.5\text{ GiB}$ $\Mzero$) achieves strong language modeling alongside $53.0\%$ 64K RULER accuracy and $40.52$ PG19-64K perplexity (\cref{tab:long_results}).

\paragraph{Capacity and training data.}
We scale both the pretrained and session tables by increasing the number of pages $P$ per group at fixed page size.
For each token, each of the four groups selects $R=4$ of its $P$ page addresses and uses the same addresses to read both tables.
Thus, each \NSD{} layer selects 16 addresses per token and reads 16 pages from each table (32 in total), regardless of $P$. At the largest training budget for each backbone, perplexity decreases monotonically with capacity (\cref{fig:capacity}(a)), while mean zero-shot accuracy peaks at intermediate capacities, motivating our default choices of 384 MiB at $0.13\mathrm{B}$ and 768~MiB~at~$0.4\mathrm{B}$.

On the $0.4\mathrm{B}$ backbone, larger tables benefit most as training tokens increase: after 1.14B tokens, expanding beyond 384 MiB yields no further perplexity reduction, whereas after 8.77B tokens the largest table achieves the lowest perplexity (\cref{fig:capacity}(b)). Because each token reads a fixed number of pages, doubling the page count halves average updates per page, so larger token budgets give sparsely accessed parameters more exposure. Across all $41$ multi-scale runs ($0.13\mathrm{B}$--$1.3\mathrm{B}$), a joint $(N_d, M, D)$ effective-capacity law fits validation loss with $R^2 = 0.987$ ($\mathrm{RMSE} = 0.023\text{ nats}$). Iso-compute power-law fits~\citep{kaplan2020scaling,hoffmann2022chinchilla} further extrapolate from $0.13\mathrm{B}$--$0.4\mathrm{B}$ to $1.3\mathrm{B}$ within $0.019\text{ nats}$ and yield compute advantages of about $1.3\times$ over $3{:}1$ KDA + SWA and $1.64\times$ over Full Transformer++ (\cref{fig:scaling_laws,tab:app_scaling}).

\begin{figure*}[t]
\centering
\includegraphics[width=\textwidth]{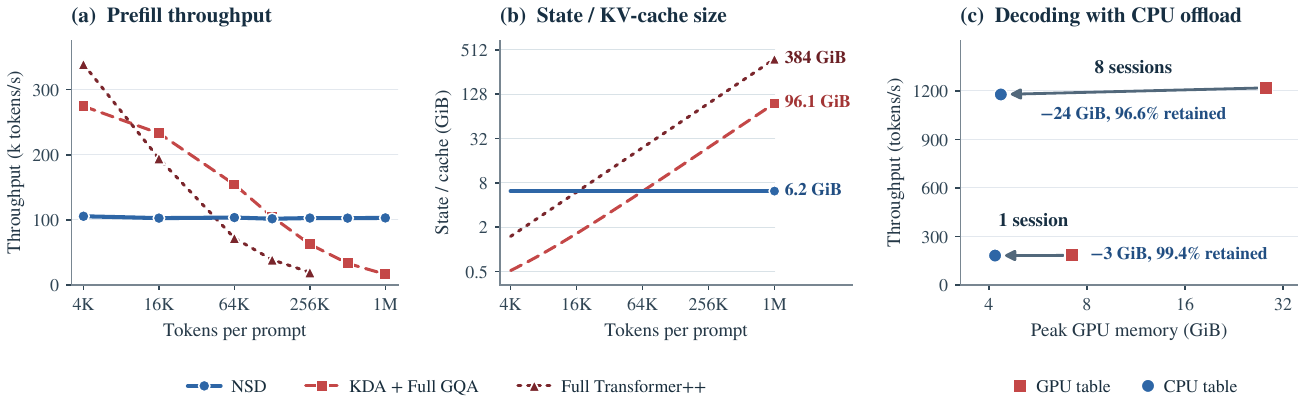}
\caption{\textbf{Inference at $1.3\mathrm{B}$.} (a) Prefill throughput for eight prompts. (b) State and KV-cache size for eight prompts (\cref{app:state_storage}), labeled at 1M tokens per prompt. Panels (a,b) use the $384\text{ MiB}$ \NSD{} configuration (\cref{app:hparams}). (c) Decoding throughput versus peak GPU memory when moving the $1.5\text{ GiB}$ main model's session tables to host memory after 4K prompts.}
\label{fig:comp_1m}
\end{figure*}

\subsection{Analysis of Memory Design}
\label{sec:exp_ablations}

We compare recurrent architectures in a separate set of 24-layer models trained for $2.04\mathrm{B}$ tokens, including a final stage at 16K. We then ablate page granularity and target write rate.

\paragraph{Recurrent architectures.}
Unlike row-addressed SDM, which suffers severe optimization degradation ($25.43$ at $4\text{K}$), \NSD{} expands recurrent memory capacity while improving language modeling, achieving the lowest perplexity at both 4K and 16K among all four recurrent architectures (\cref{tab:recurrent}) while enabling long-range associative recall.

\begin{table}[!ht]
\centering
\caption{\textbf{Comparison of recurrent architectures.} Active counts include memory entries read per token. Perplexity is measured on FineWeb-Edu. Bold and underline mark the best and second-best scores.}
\label{tab:recurrent}
\tabstyle
\setlength{\tabcolsep}{5.8pt}
\begin{tabular}{lrrr}
\toprule
Model & Active Params & 4K PPL $\downarrow$ & 16K PPL $\downarrow$ \\
\midrule
GDN & 0.38B & \underline{19.52} & \underline{20.25} \\
KDA & 0.37B & 19.65 & 20.36 \\
SDM & 0.32B & 25.43 & 27.04 \\
\rowcolor{rowhl}
\NSD{} (Ours) & 0.39B & \textbf{19.23} & \textbf{20.09} \\
\bottomrule
\end{tabular}
\end{table}

\paragraph{Page size.}
Holding the active budget fixed at 64 rows per group, page size trades independent routing choices against contiguous access (\cref{tab:rates}). At fixed $384\text{ MiB}$ capacity, a $4\text{ KiB}$ page ($r{=}16$) preserves four routing choices per group, whereas doubling to $8\text{ KiB}$ ($r{=}32$) leaves only two choices and lowers 64K RULER accuracy from $36.7\%$ to $22.4\%$ with little further reduction in whole-page transfer time. Conversely, halving to $2\text{ KiB}$ ($r{=}8$) doubles routing addresses per step and falls below the $4\text{ KiB}$ OS base page, forfeiting zero-waste whole-page DMA transfers. We therefore adopt $4\text{ KiB}$ pages in BF16.

\paragraph{Target write rate.}
During training, the write threshold $\tau_g$ adapts to match a target write rate $\kappa$ and remains frozen at inference (\cref{sec:surprise}). A higher target admits more tokens into memory, whereas a lower target reduces interference with earlier associations (\cref{eq:mean_retention}). Varying $\kappa$ at fixed $384\text{ MiB}$ capacity and $4\text{ KiB}$ page size (\cref{tab:rates}), raising $\kappa$ from $10\%$ to $20\%$ improves both 64K PG19 perplexity and RULER accuracy. At $35\%$, retrieval improves slightly while PG19 perplexity rises, motivating $\kappa{=}20\%$ as our default.

\subsection{System Efficiency}
\label{sec:systems}

We evaluate hardware efficiency across training, long-context prefill, and concurrent decoding. Across all three stages, $4\text{ KiB}$ paging bounds memory movement: training coalesces sparse WY updates into contiguous page tiles, prefill reuses a fixed page table across blocks, and concurrent decoding shares $\Mzero$ on the GPU while accessing session pages directly in host memory.

\paragraph{Training kernel.}
Holding the active budget fixed at 64 rows per group (at batch size 8 and sequence length 4K), grouping scattered row updates into four $4\text{ KiB}$ pages reduces the combined forward and backward time of the chunkwise WY kernel from 172 to 29 ms ($5.9\times$ speedup), turning sparse delta recurrence into a practical pretraining primitive.

\begingroup
\clubpenalties 3 10000 10000 0
\paragraph{Prefill throughput.}
We benchmark batched prefill from 4K to 1M tokens per prompt at $1.3\mathrm{B}$ with eight concurrent prompts (\cref{fig:comp_1m}(a); protocol in \cref{app:hparams}).
Full-attention layers incur $O(T^2)$ prefill compute~\citep{dao2022flashattention,dao2024flashattention2}, causing both Transformer++ and $3{:}1$ KDA + Full GQA to slow down sharply as the prefix grows.
By contrast, \NSD{} accesses a fixed number of pages per token in $O(T)$ time, sustaining around $103\text{K}$ tokens/s from 64K to 1M and completing the 1M batch in $81.6$ seconds ($6.3\times$ faster than the hybrid).
Single-stream prefill on the $1.5\text{ GiB}$ main model similarly sustains $65\text{K}$--$69\text{K}$ tokens/s up to 10M tokens at a constant $10.56\text{ GiB}$ memory footprint.\par
\endgroup

Attention KV caches also grow linearly with prompt length, reaching $96.1\text{ GiB}$ for KDA + Full GQA and $384\text{ GiB}$ for Transformer++ across eight 1M prompts, whereas \NSD{} retains a fixed $6.2\text{ GiB}$ state (\cref{fig:comp_1m}(b)).
Including weights and workspace, measured peak GPU memory at 1M drops from $111.6\text{ GiB}$ for the hybrid to $32.4\text{ GiB}$ for \NSD{}.

\paragraph{Concurrent decoding.}
During decoding, all requests share the read-only $1.5\text{ GiB}$ BF16 table $\Mzero$ on the GPU. Each request stores its mutable session table $\DeltaS_t$ in FP32 ($3\text{ GiB}$, or $8\text{ KiB}$ per page) to preserve long-horizon accumulation precision.
Unified virtual addressing lets the GPU read and update selected session pages directly in host memory, freeing $3\text{ GiB}$ of GPU memory for one request and $24\text{ GiB}$ for \mbox{eight (\cref{fig:comp_1m}(c))}.

With eight 4K prompts, offloading reduces peak GPU memory from $28.35$ to $4.35\text{ GiB}$ and retains $96.6\%$ of aggregate decoding throughput (\cref{tab:host_decode}). The two placements produce identical greedy continuations.

\section{Related Work}
\label{sec:related}

\paragraph{Recurrent memory updates.}
Linear attention accumulates key--value outer products~\citep{katharopoulos2020transformers}.
RetNet applies fixed exponential decay~\citep{sun2023retentive}, while Mamba, Mamba-2, and GLA learn input-dependent decay~\citep{gu2023mamba,dao2024transformers,yang2024gla}.
DeltaNet uses the value predicted at the write key to compute a rank-one error correction~\citep{schlag2021linear,yang2024deltanet}, and GDN and KDA combine this correction with scalar and channel-wise decay, respectively~\citep{yang2025gdn,kimiteam2025kda}.

DeltaProduct composes several generalized Householder transformations per token~\citep{siems2025deltaproduct}.
Gated DeltaNet-2 controls erasure and writing with separate gates~\citep{hatamizadeh2026gdn2}, while TTT and Titans explore nonlinear memory updates~\citep{sun2024ttt,behrouz2025titans}.
\NSD{} uses two prediction errors for distinct purposes.
The local KDA residual controls whether a group writes, and the session residual determines the correction shared by its selected pages.

\paragraph{Addressing recurrent state.}
Slot-based models bound state size by summarizing the prefix in a fixed number of slots~\citep{peng2022abc}.
Gated Slot Attention links two gated linear attention layers through a softmax~\citep{zhang2024gsa}, and Gated Slot Attention-2 corrects both key and value memories~\citep{li2026gsa2}.
Sparse addressing limits how much of that state each token accesses~\citep{kanerva1988sparse,rae2016scaling,bricken2021attention}.
MoM routes tokens among dense matrices~\citep{du2025mom}, SSE expands the state of GLA~\citep{pan2026sse}, and RAM-Net directly addresses individual slots~\citep{xiao2026ramnet}.

In \NSD{}, a single write address selects a page of $r$ contiguous rows.
A learned direction determines their relative weights.
SDM~\citep{cabannes2026sdm} assigns a separate address and weight to each row.
Both methods jointly predict a single value from all selected rows and update them with a shared residual.
For the same number of active rows, \NSD{} uses $1/r$ as many write addresses as SDM.

\paragraph{Pretrained and session memory.}
PKM, PEER, and Memory Layers increase parametric capacity through sparse lookup~\citep{lample2019large,he2024peer,berges2025memory}.
Engram uses local $n$-grams to index pretrained embeddings~\citep{cheng2026engram}.
These tables remain fixed at inference.
Integral DeltaNet~\citep{oh2026integral} maintains a delta state and a weighted history of that state, both of which evolve with the input.
\NSD{} pairs a shared pretrained table $\Mzero$ with a private session table $\DeltaS_t$.
Reading both at the same addresses lets a request use new associations without modifying the knowledge available to other requests.

\paragraph{Long-context attention and serving.}
Hybrid architectures combine recurrence with full attention~\citep{minimax2025minimax01,kimiteam2025kda,qwen2025next} or sparse and local attention~\citep{zai2026glm53flash,moonshot2026k31pro,diao2026causalvit}.
Infini-attention combines local attention with a compressive memory for earlier segments~\citep{munkhdalai2024infini}.
In attention layers, a sparse address selects part of the token history.
DeepSeek Sparse Attention (DSA) selects individual tokens~\citep{deepseekai2025v32}, NSA and MoBA select token blocks~\citep{yuan2025nsa,lu2025moba}, and Qwen Sparse Attention (QSA) indexes compact prefix blocks~\citep{qiu2026qwen38,qwen2026qwen4}.

\begin{samepage}
Compression and reuse reduce the storage required for cached representations~\citep{deepseekai2026v41flash,yang2026loom}.
Serving systems manage this storage through paging~\citep{kwon2023pagedattention} and offloading~\citep{sheng2023flexgen,lee2024infinigen,sun2025shadowkv,xu2026mflashkv}.
MFlashKV~\citep{xu2026mflashkv} and \NSD{} both align memory accesses to $4\text{ KiB}$ pages.
MFlashKV pages hold cached keys and values from the prefix.
Each \NSD{} session page holds a recurrent matrix that successive tokens update in place, keeping the total address space fixed as the sequence~grows.

\end{samepage}
\section{Conclusion}
\label{sec:conclusion}

We introduced \textbf{Native Sparse DeltaNet} (\NSD{}), a purely recurrent, linear-time architecture that organizes sparse recurrent memory into hardware-aligned matrix pages.
As total memory grows, a product-key router selects a fixed number of pages per token while a learned within-page direction distributes updates across rows, reducing independent write addresses by an order of magnitude without shrinking the active row budget.

Scaling memory capacity and governing write admission serve complementary roles.
Analytically, increasing state capacity or lowering write frequency extends the memory horizon, while empirical streaming up to $10\mathrm{M}$ tokens highlights the role of query-specific page overlap and directional alignment.
Separating read-only pretrained memory $\Mzero$ from zero-decay session memory $\DeltaS_t$ pairs cross-document parametric knowledge with prompt-specific associative state.

\NSD{} achieves the highest mean zero-shot accuracy at $0.13\mathrm{B}$ and $0.4\mathrm{B}$. At $1.3\mathrm{B}$, it leads on PG19 at $64\text{K}$ and on RULER from $16\text{K}$ to $64\text{K}$. In single-needle retrieval tests, peak GPU memory stays at $10.56\text{ GiB}$ from $128\text{K}$ to $10\mathrm{M}$ tokens.
Moreover, $4\text{ KiB}$-aligned paging accelerates block-sparse WY training by $5.9\times$ and allows concurrent sessions to decode directly over host-resident session tables, cutting GPU memory by up to $85\%$ while retaining over $96\%$ of GPU throughput.
Finally, the clean separation between shared $\Mzero$ and private $\DeltaS_t$ offers a natural foundation for continual learning, where future work can consolidate selected session updates into shared pretrained memory.

\par\endgroup

\renewcommand{\bibfont}{\fontsize{10}{\ifxetex 10.9\else 11.35\fi}\selectfont\interlinepenalty=10000\relax}
\setlength{\bibsep}{2pt plus 0.3pt minus 0.2pt}
\bibliography{references}
\bibliographystyle{icml2026}

\newpage
\appendix
\renewcommand{\topfraction}{0.94}
\renewcommand{\textfraction}{0.05}
\renewcommand{\floatpagefraction}{0.9}
\widowpenalty=10000
\clubpenalty=10000
\onecolumn
\section{Proofs, Layer Details, and Algorithms}
\label{app:proofs}

\subsection{Block-Sparse WY Updates and Equivalence}
\label{app:wy_system}

We process training sequences in chunks of $C=64$ tokens and split any chunk that spans a document boundary so that each segment contains $C'\le C$ tokens from a single document. The session state resets between documents.

\paragraph{Within-segment interactions.}
Let $a_t^w=a_t$ and $a_t^r\in\R^P$ store the write and read page weights at the selected indices, with zeros elsewhere, so that $z_t=a_t^w\otimes k_{\mathrm{loc},t}$.
The inner product of two block-sparse keys factors into a page overlap and a local inner product.
We evaluate the overlaps $O^{ww}_{t,s}=\inner{a_t^w}{a_s^w}$ and $O^{rw}_{t,s}=\inner{a_t^r}{a_s^w}$ by matching only the selected page indices.

The write prediction at step $t$ uses the state prior to the current update, whereas the read incorporates it.
Hence the write interaction matrix $L$ is strictly lower triangular and the read interaction matrix $G_{qk}$ includes the diagonal:
\begin{align*}
 L_{t,s}&=\1[t>s]\,b_t O_{t,s}^{ww}
       \inner{k_{\mathrm{loc},t}}{k_{\mathrm{loc},s}},\\
 (G_{qk})_{t,s}&=\1[t\ge s]\,O_{t,s}^{rw}
       \inner{q_{\mathrm{loc},t}}{k_{\mathrm{loc},s}} .
\end{align*}
Let $S_{\mathrm{in}}$ denote the session state at segment entry.
We compute $H_{\mathrm{write}}$ by evaluating \eqref{eq:joint_prediction} for each token against $S_{\mathrm{in}}$ and stack the target values as rows of $V_s$.
A single unit lower-triangular solve yields all write corrections:
\begin{equation}
 (I+L)V_{\mathrm{new}}=\Diag(b)(V_s-H_{\mathrm{write}}).
 \label{eq:parallel_solve}
\end{equation}

\begin{proposition}[Equivalence to sequential updates]
\label{prop:wy_equiv}
Fix the routing decisions, local directions, target values, and write strengths within a segment.
In exact arithmetic, the equations below produce the same readouts and exit state as sequential updates \eqref{eq:pdm_update}--\eqref{eq:co_read}, where $V_{\mathrm{new},t}$ denotes row $t$ of the solution to \eqref{eq:parallel_solve} as a column vector:
\begin{align}
  Y_{\Delta,t} &= \textstyle\sum_{n=1}^{R}\!\gamma_{r,t,n} S_{\mathrm{in}}[\mathrm{idx}_{r,t,n}]^{\!\top} q_{\mathrm{loc},t}
  + \textstyle\sum_{s \le t}\!(G_{qk})_{t,s} V_{\mathrm{new},s}, \label{eq:wy_out} \\
  S_{\mathrm{out}}[p] &= S_{\mathrm{in}}[p]
  + \textstyle\sum_{t=1}^{C'}\sum_{m:\mathrm{idx}_{w,t,m}=p}\!\gamma_{w,t,m} k_{\mathrm{loc},t} V_{\mathrm{new},t}^{\!\top}. \label{eq:wy_state}
\end{align}
\end{proposition}
\begin{proof}
Fix a single-document segment of length $C' \le C$ with entry state $S_{\mathrm{in}}$ and zero decay ($\alpha \equiv 1$). Define the effective correction vector
\begin{equation}
  V_{\mathrm{new},t} \triangleq b_t \Big(v_{s,t} - \sum_{m=1}^{W} \gamma_{w,t,m}\, S_{t-1}[\mathrm{idx}_{w,t,m}]^{\!\top} k_{\mathrm{loc},t}\Big) \in \R^{V},
  \label{eq:app_vnew}
\end{equation}
and the entry-state prediction $H_{\mathrm{write},t} \triangleq \sum_{m=1}^{W} \gamma_{w,t,m}\, S_{\mathrm{in}}[\mathrm{idx}_{w,t,m}]^{\!\top} k_{\mathrm{loc},t}$. By induction on $t \in \{1, \ldots, C'\}$,
\begin{equation}
  S_t[p] = S_{\mathrm{in}}[p] + \sum_{s=1}^{t} \sum_{n:\,\mathrm{idx}_{w,s,n}=p} \big(\gamma_{w,s,n}\, k_{\mathrm{loc},s}\big) V_{\mathrm{new},s}^{\!\top}.
  \label{eq:app_ind}
\end{equation}
Substituting \eqref{eq:app_ind} for $S_{t-1}[\mathrm{idx}_{w,t,m}]$ into \eqref{eq:app_vnew} gives
\begin{align}
  V_{\mathrm{new},t}
  &= b_t(v_{s,t} - H_{\mathrm{write},t}) - b_t\sum_{s=1}^{t-1}\!\left(\sum_{m=1}^{W}\sum_{n=1}^{W}\1[\mathrm{idx}_{w,t,m}{=}\mathrm{idx}_{w,s,n}]\,\gamma_{w,t,m}\gamma_{w,s,n}\right)\!\inner{k_{\mathrm{loc},t}}{k_{\mathrm{loc},s}} V_{\mathrm{new},s} \nonumber \\
  &= b_t(v_{s,t} - H_{\mathrm{write},t}) - \sum_{s=1}^{t-1} L_{t,s}\, V_{\mathrm{new},s}.
  \label{eq:app_wy_sys}
\end{align}
Stacking $t = 1, \ldots, C'$ yields $(I + L) V_{\mathrm{new}} = \Diag(b)(V_s - H_{\mathrm{write}})$, which is unit lower-triangular and always invertible with $A = (I + L)^{-1}$. Substituting \eqref{eq:app_ind} into \eqref{eq:co_read} gives \eqref{eq:wy_out} ($\Mzero$ is read separately), and evaluating \eqref{eq:app_ind} at $t{=}C'$ yields \eqref{eq:wy_state}. Because $b_t = 0$ implies $V_{\mathrm{new},t} = \mathbf{0}$, compacting inactive writes leaves all forward states and readouts unchanged.
\end{proof}

\paragraph{Compaction and backward pass.}
Tokens with $b_t=0$ contribute zero correction; we omit them from the triangular solve while evaluating readouts at every position.
During backpropagation, we save pre-update slices of modified pages in an undo log~\citep{rae2016scaling,cabannes2026sdm}, with each value-column tile maintaining its own segment generation tag (\cref{alg:wy_train}).

\subsection{Perturbation-Decay Analysis}
\label{app:horizon_proof}

\begin{proposition}[Expected perturbation decay under independent writes]
\label{prop:horizon_snr}
Stack the $P$ session pages of one group into $\DeltaS_t \in \R^{(Pr) \times V}$ and form the zero-extended write key $z_t = a_t \otimes k_{\mathrm{loc},t} \in \R^{Pr}$ with $\norm{z_t}_2 = 1$. Under \eqref{eq:pdm_update} with $b_t \in [0, 1.6]$, holding subsequent inputs, keys, and write gates fixed, an initial perturbation $\delta S_0$ evolves via $\delta S_t = (I_{Pr} - b_t z_t z_t^\top)\delta S_{t-1}$.
Let independent, identically distributed active writes have second-moment matrix $Q \triangleq \mathbb{E}[b_t z_t z_t^\top \mid b_t > 0] \in \R^{(Pr)\times(Pr)}$:
\begin{enumerate}\setlength{\itemsep}{1pt}\setlength{\parskip}{0pt}
  \item Under independent Bernoulli writes of rate $\kappa$ per token, $\mathbb{E}[\delta S_T] = (I_{Pr} - \kappa Q)^T \delta S_0$; under an independent Poisson write process of rate $\kappa$,
  \begin{equation}
    \mathbb{E}[\delta S_T] = \exp(-\kappa T Q)\,\delta S_0.
    \label{eq:app_exact_prop}
  \end{equation}
  \item Under the isotropic approximation $Q \approx \frac{\bar{b}}{Pr} I_{Pr}$ with $\bar{b}=\mathbb{E}[b_t \mid b_t > 0]$, \eqref{eq:app_exact_prop} reduces to scalar decay $\mathbb{E}[\delta S_T] = e^{-T/\tau_{\mathrm{mem}}}\,\delta S_0$ with timescale $\tau_{\mathrm{mem}} = Pr / (\bar{b}\kappa)$.
\end{enumerate}
\end{proposition}
\begin{proof}
Subtracting two trajectories differing initially by $\delta S_0$ gives $\delta S_t = (I_{Pr} - b_t z_t z_t^\top)\delta S_{t-1}$, which has eigenvalue $1$ orthogonal to $z_t$ and $1{-}b_t \in [-0.6, 1]$ along $z_t$. Taking expectations over independent Bernoulli writes yields $(I_{Pr} - \kappa Q)^T \delta S_0$; conditioning on $K \sim \mathrm{Poisson}(\kappa T)$ yields $\sum_{k=0}^\infty \frac{(\kappa T)^k e^{-\kappa T}}{k!}(I_{Pr}-Q)^k \delta S_0 = \exp(-\kappa T Q)\delta S_0$. Substituting $Q \approx \frac{\bar{b}}{Pr} I_{Pr}$ directly gives scalar contraction with timescale $\tau_{\mathrm{mem}} = Pr/(\bar{b}\kappa)$, recovering \eqref{eq:mean_retention}.
\end{proof}

\subsection{Memory-Layer Equations and State Placement}
\label{app:details}

Each \NSD{} layer uses $G=4$ independent memory groups with $W=R=4$ selected pages per token and shared layout
\begin{equation}
 \Mzero,\DeltaS_t\in\R^{G\times P\times r\times V},
 \qquad \DeltaS_0=0 .
 \label{eq:m0_deltas_split}
\end{equation}
Each group predicts unit within-page directions $k_{\mathrm{loc},t}, q_{\mathrm{loc},t} \in \mathbb{S}^{r-1}$.

\paragraph{Router and local coordinates.}
Let $\mathrm{DNorm}(z; \varepsilon) = z \odot w / \sqrt{\frac{1}{d}\norm{z}_2^2 + \varepsilon^2}$ ($\varepsilon{=}10^{-2}$) denote damped RMS normalization. From a document-isolated causal 4-token convolution $u_t = \mathrm{SiLU}(\mathrm{Conv1d}_4(x_{t-3:t}))$ with document IDs $d_t$, we form routing contexts
\begin{equation*}
  u_t^{\mathrm{prev}} = \begin{cases} u_{t-1}, & t > 1 \land d_t {=} d_{t-1}, \\ 0.5\,\sg(u_t), & \text{otherwise}, \end{cases}
  \qquad c_t^{\mathrm{key}} = \mathrm{DNorm}(u_t^{\mathrm{prev}} + \tanh(\omega) \odot u_t), \qquad c_t^{\mathrm{qry}} = \mathrm{DNorm}(u_t).
\end{equation*}
The product-key router~\citep{lample2019large} projects $c_t^{\mathrm{key}}$ and $c_t^{\mathrm{qry}}$ into $G$ keys of width $64$, splits each into two $32$-D L2-normalized halves ($\varepsilon{=}10^{-3}$), and scores them against L2-normalized codebooks $(C_g^{(1)}, C_g^{(2)})$ scaled by a learned temperature (initialized to $4.0$, clipped to $[e^{-1}, e^{2.5}]$). We retain the top $\min(k_i, \max(W, 16))$ candidates per codebook, select the global top-$W$ (or top-$R$) Cartesian sums, apply softmax over the selected scores, and L2-normalize to obtain $\gamma$. Training includes a load-balancing loss of weight $0.02$:
\begin{equation*}
  \mathcal{L}_{\mathrm{bal}} = \frac{0.02}{G}\sum_{g=1}^G \Big(\max\!\big(0, k_1 \textstyle\sum_{i=1}^{k_1} \bar{p}_{1,g,i} f_{1,g,i} - 1\big) + \max\!\big(0, k_2 \textstyle\sum_{j=1}^{k_2} \bar{p}_{2,g,j} f_{2,g,j} - 1\big)\Big).
\end{equation*}
Local query projections share weights with key projections via $W_{\mathrm{qry}} = W_{\mathrm{loc}} + 0.25 W_\delta$, followed by L2 normalization. We initialize $\Mzero \sim \mathcal{N}(0, (0.08/\sqrt{r})^2)$.

\paragraph{Write gate and norm-ratio fusion.}
From the local KDA correction $v_{\mathrm{new},f,t} = \beta_{f,t}(v_{f,t} - \widetilde{S}_{f,t}^{\!\top} k_{f,t})$, we recover a damped prediction residual with straight-through gradient $\partial e_{\mathrm{loc}} / \partial v_f = I$:
\begin{equation*}
  e_{\mathrm{loc},t} = v_{f,t} + \sg\!\left(\frac{\beta_{f,t}}{\beta_{f,t}^2 + 4\times 10^{-4}}\,v_{\mathrm{new},f,t} - v_{f,t}\right).
\end{equation*}
For each group $g$, we project $e_{g,t} = (W_e e_{\mathrm{loc},t})_g$, compute its RMS magnitude $\mu_{g,t} = \norm{\sg(e_{g,t})}_2 / \sqrt{V}$, and standardize it as $\tilde{m}_{g,t} = \mathrm{clip}((\mu_{g,t} - \bar{\mu}_g)/\max(\bar{\sigma}_g, 10^{-5}), -6, 12)$.
Buffers $(\bar{\mu}_g, \bar{\sigma}_g, \tau_g)$ remain frozen during every forward pass and throughout inference; after each training step, $(\bar{\mu}_g, \bar{\sigma}_g)$ update via EMA (decay $0.90$) and $\tau_g \leftarrow \mathrm{clip}(\tau_g + 0.10(\hat{\rho}_g - \kappa), -10, 10)$, where $\hat{\rho}_g$ is the batch write rate.
We compute $s_{g,t} = \mathrm{softplus}(w_g)\tilde{m}_{g,t} + 2\tanh(0.5 W_{\mathrm{sem},g} x_t)$, apply \eqref{eq:relu_surprise} with $\theta{=}0.25$, and set $b_{g,t} = 1.6\,\sigma((W_\beta x_t)_g)\,g_{w,g,t}$ and $v_{s,g,t} = e_{g,t} + (W_v x_t)_g$.

Stacking the group readouts \eqref{eq:co_read} yields $y_{0,t}$ and $y_{\Delta,t}$.
Before normalizing and projecting both streams to the KDA head dimensions, we compute the stabilized norm ratio $\eta_{\Delta,t} = \sg(\max(0, \sqrt{\norm{y_{\Delta,t}}_F^2 + 10^{-8}} - 10^{-4}) / (\sqrt{\norm{y_{0,t}}_F^2 + 10^{-6}} + 0.1))$.
The fusion gates in \eqref{eq:overlay_fusion} are
\begin{equation}
 g_{1,t}=\sigma(W_{g1}x_t+c_{g1}-\zeta\eta_{\Delta,t}),\qquad
 g_{2,t}=\sigma(W_{g2}x_t+c_{g2}),
 \label{eq:shadow_gates}
\end{equation}
with $\zeta = \mathrm{softplus}(\tilde{\zeta})$ initialized near $1.0$, $c_{g1}{=}-1.0$, and $c_{g2}{=}-0.5$. The fused heads then pass through KDA's gated RMS normalization and output projection~\citep{kimiteam2025kda}.

\paragraph{Streaming and state placement.}
During streaming prefill, inputs are processed in blocks of $16\text{K}$ tokens while carrying KDA states, convolution histories, and session pages across blocks.
Each FP32 session page of shape $16\times128$ occupies $8\text{ KiB}$, and unallocated pages read as zero.
GPU-resident sessions allocate pages via copy-on-write~\citep{kwon2023pagedattention}.
For host-resident sessions, $\Mzero$ remains on the GPU while GPU kernels read and update $\DeltaS_t$ directly in pinned host memory over unified virtual addressing (UVA; \cref{alg:decode}).

\begin{algorithm}[htbp]
\caption{Block-Sparse Chunkwise WY Forward and Undo-Log Backward (\NSD{})}
\label{alg:wy_train}
\begin{algorithmic}[1]\footnotesize
  \STATE \textbf{Input:} $k_{\mathrm{loc}}, q_{\mathrm{loc}} \in \R^{B \times G \times T \times r}$, $v_s \in \R^{B \times G \times T \times V}$, write strengths $b$, page indices and weights $(\mathrm{idx}_w, \gamma_w), (\mathrm{idx}_r, \gamma_r)$, document segment IDs $\mathrm{seg}$.
  \STATE Partition $T$ into $N_T = \lceil T/C \rceil$ chunks ($C{=}64$); split chunks at document boundaries and compact inactive writes ($b_t{=}0$) while retaining all read positions.
  \STATE \textbf{Kernel 1 (Parallel over $c, b, g$):} Compute segment-isolated $O^{ww}, O^{rw}, L, G_{qk}$ and $A = (I + L)^{-1}$ in FP32.
  \STATE Initialize live state $S_{\mathrm{live}} \in \R^{BG \times P \times r \times V} \leftarrow \mathbf{0}$ and tile-local generation tags $\mathrm{gen}_{\mathrm{live}} \in \mathbb{Z}^{N_V \times BG \times P} \leftarrow -1$ ($N_V = \lceil V/16 \rceil$).
  \STATE \textbf{Kernel 2 (Parallel over value tiles $i_v \in \{1..N_V\}$ and $b, g$; sequential over $c$):}
  \FOR{$c = 1$ to $N_T$ (and each document segment inside chunk $c$)}
    \STATE Read $H_{\mathrm{write}}$ and $Y_{\mathrm{inter}}$ from $S_{\mathrm{live}}$, treating pages with $\mathrm{gen}_{\mathrm{live}}[i_v, \cdot, p] \neq \mathrm{seg}$ as $\mathbf{0}$ and zeroing stale pages before writing.
    \STATE $V_{\mathrm{new}} \leftarrow A(\Diag(b)(V_s^{(c)} - H_{\mathrm{write}})); \quad Y_\Delta^{(c)} \leftarrow Y_{\mathrm{inter}} + G_{qk} V_{\mathrm{new}}$.
    \STATE Save pre-update slices and tags of modified pages to the undo log; apply \eqref{eq:wy_state} and set $\mathrm{gen}_{\mathrm{live}}[i_v, \cdot, p] \leftarrow \mathrm{seg}$.
  \ENDFOR
  \STATE \textbf{Backward:} Traverse $c = N_T \ldots 1$ in reverse, restoring modified pages and tags from the undo log, resetting adjoints across segment boundaries, and differentiating \eqref{eq:wy_out}--\eqref{eq:wy_state} in $O(u W r V)$ undo memory per layer ($u$: active group-token writes).
\end{algorithmic}
\end{algorithm}

\begin{algorithm}[htbp]
\caption{\NSD{} Synchronous Single-Step Decoding (GPU CoW or Pinned Host Memory)}
\label{alg:decode}
\begin{algorithmic}[1]\footnotesize
  \STATE \textbf{GPU:} Run the local KDA branch \eqref{eq:dense_delta}, prefix-causal write gate $b_{g,t}$ \eqref{eq:relu_surprise} with frozen buffers, and product-key router to produce $(\mathrm{idx}_r, \gamma_r, \mathrm{idx}_w, \gamma_w, q_{\mathrm{loc}}, k_{\mathrm{loc}}, v_s)$.
  \STATE \textbf{Session-Page Engine (GPU CoW or Host DRAM, per group $g$, via page table $\mathrm{PT}$):}
  \STATE \quad \textbf{if} $b_{g,t} > 0$ \textbf{then}:
  \STATE \qquad (i) Resolve all $W$ destination pages, allocating missing pages on first write; (ii) read current contents; (iii) compute the joint prediction $\hat{v}_{g,t}$; (iv) apply all $W$ updates \eqref{eq:pdm_update} synchronously.
  \STATE \quad (v) Perform inclusive readout \eqref{eq:co_read} over $\Mzero[g, \mathrm{idx}_{r,n}]$ and allocated session pages $\DeltaS[g, \mathrm{PT}[\mathrm{idx}_{r,n}]]$ (treating $\mathrm{PT}[p]{=}{-}1$ as $\mathbf{0}$) to return $(y_{0,g}, y_{\Delta,g})$.
  \STATE \textbf{GPU:} Compute $\eta_{\Delta,t}$ from $(y_0, y_\Delta)$ and apply gated fusion \eqref{eq:shadow_gates} and \eqref{eq:overlay_fusion}.
\end{algorithmic}
\end{algorithm}

\FloatBarrier
\section{Parameter Accounting and Scaling Analysis}
\label{app:scaling}

\subsection{Parameter Accounting}
\label{app:params}

\Cref{tab:app_params} separates active dense parameters ($N_d$) from the read-only pretrained memory table $\Mzero$ ($M$).
All models within a given scale share a $49{,}152$ vocabulary, tied input--output embeddings, and identical backbone dimensions $(L, d, d_{\mathrm{ff}})$.
When $\Mzero$ is enabled, each token reads $L_{\mathrm{mem}} G R r V$ static entries ($0.10\mathrm{M}$ at 12 layers and $0.20\mathrm{M}$ at 24 layers).

\begin{table}[!htbp]
\caption{\textbf{Parameter counts by architecture.} Shading marks the default \NSD{} model at each scale. At $1.3\mathrm{B}$, the main model uses a 1.5 GiB pretrained table; the prefill benchmarks in \cref{fig:comp_1m}(a,b) use a 384 MiB table.}
\label{tab:app_params}
\begin{center}
\tabstyle
\setlength{\tabcolsep}{3.2pt}
\begin{tabular}{llcrrrr}
\toprule
Scale & Architecture & $L / d / H / H_{\mathrm{kv}} / d_{\mathrm{ff}}$ & Active Dense ($N_d$) & Sparse / token & Pretrained $\Mzero$ ($M$) & Total \\
\midrule
$0.13\mathrm{B}$ & $3{:}1$ KDA + SWA-256 & $12 / 768 / 6 / 2 / 2048$ & $124.0\mathrm{M}$ & $0.00\mathrm{M}$ & $0.0\mathrm{M}$ & $124.0\mathrm{M}$ \\
 & $3{:}1$ KDA + Full GQA & $12 / 768 / 6 / 2 / 2048$ & $124.0\mathrm{M}$ & $0.00\mathrm{M}$ & $0.0\mathrm{M}$ & $124.0\mathrm{M}$ \\
 & \NSD{} ($\Mzero{=}0$) & $12 / 768 / 6 / \text{--} / 2048$ & $132.1\mathrm{M}$ & $0.00\mathrm{M}$ & $0.0\mathrm{M}$ & $132.1\mathrm{M}$ \\
 & \NSD{} ($96\text{ MiB}$) & $12 / 768 / 6 / \text{--} / 2048$ & $133.3\mathrm{M}$ & $0.10\mathrm{M}$ & $50.3\mathrm{M}$ & $183.6\mathrm{M}$ \\
 & \NSD{} ($192\text{ MiB}$) & $12 / 768 / 6 / \text{--} / 2048$ & $133.3\mathrm{M}$ & $0.10\mathrm{M}$ & $100.7\mathrm{M}$ & $234.0\mathrm{M}$ \\
\rowcolor{rowhl}
 & \textbf{\NSD{} ($384\text{ MiB}$)} & $12 / 768 / 6 / \text{--} / 2048$ & $133.3\mathrm{M}$ & $0.10\mathrm{M}$ & $201.3\mathrm{M}$ & $334.6\mathrm{M}$ \\
 & \NSD{} ($768\text{ MiB}$) & $12 / 768 / 6 / \text{--} / 2048$ & $133.4\mathrm{M}$ & $0.10\mathrm{M}$ & $402.7\mathrm{M}$ & $536.1\mathrm{M}$ \\
\midrule
$0.4\mathrm{B}$ & GDN & $24 / 1024 / 8 / \text{--} / 2816$ & $384.5\mathrm{M}$ & $0.00\mathrm{M}$ & $0.0\mathrm{M}$ & $384.5\mathrm{M}$ \\
 & KDA & $24 / 1024 / 8 / \text{--} / 2816$ & $371.8\mathrm{M}$ & $0.00\mathrm{M}$ & $0.0\mathrm{M}$ & $371.8\mathrm{M}$ \\
 & SDM & $24 / 1024 / 8 / \text{--} / 2816$ & $317.0\mathrm{M}$ & $0.20\mathrm{M}$ & $402.7\mathrm{M}$ & $719.6\mathrm{M}$ \\
 & $3{:}1$ KDA + SWA-256 & $24 / 1024 / 8 / 2 / 2816$ & $359.1\mathrm{M}$ & $0.00\mathrm{M}$ & $0.0\mathrm{M}$ & $359.1\mathrm{M}$ \\
 & $3{:}1$ KDA + Full GQA & $24 / 1024 / 8 / 2 / 2816$ & $359.1\mathrm{M}$ & $0.00\mathrm{M}$ & $0.0\mathrm{M}$ & $359.1\mathrm{M}$ \\
 & \NSD{} ($\Mzero{=}0$) & $24 / 1024 / 8 / \text{--} / 2816$ & $383.8\mathrm{M}$ & $0.00\mathrm{M}$ & $0.0\mathrm{M}$ & $383.8\mathrm{M}$ \\
 & \NSD{} ($192\text{ MiB}$) & $24 / 1024 / 8 / \text{--} / 2816$ & $387.0\mathrm{M}$ & $0.20\mathrm{M}$ & $100.7\mathrm{M}$ & $487.7\mathrm{M}$ \\
 & \NSD{} ($384\text{ MiB}$) & $24 / 1024 / 8 / \text{--} / 2816$ & $387.0\mathrm{M}$ & $0.20\mathrm{M}$ & $201.3\mathrm{M}$ & $588.3\mathrm{M}$ \\
\rowcolor{rowhl}
 & \textbf{\NSD{} ($768\text{ MiB}$)} & $24 / 1024 / 8 / \text{--} / 2816$ & $387.1\mathrm{M}$ & $0.20\mathrm{M}$ & $402.7\mathrm{M}$ & $789.7\mathrm{M}$ \\
 & \NSD{} ($1.5\text{ GiB}$) & $24 / 1024 / 8 / \text{--} / 2816$ & $387.1\mathrm{M}$ & $0.20\mathrm{M}$ & $805.3\mathrm{M}$ & $1{,}192.4\mathrm{M}$ \\
\midrule
$1.3\mathrm{B}$ & Full Transformer++ & $24 / 2048 / 16 / 4 / 5632$ & $1{,}182.9\mathrm{M}$ & $0.00\mathrm{M}$ & $0.0\mathrm{M}$ & $1{,}182.9\mathrm{M}$ \\
 & $3{:}1$ KDA + Full GQA & $24 / 2048 / 16 / 4 / 5632$ & $1{,}316.1\mathrm{M}$ & $0.00\mathrm{M}$ & $0.0\mathrm{M}$ & $1{,}316.1\mathrm{M}$ \\
\rowcolor{rowhl}
 & \textbf{\NSD{} ($1.5\text{ GiB}$)} & $24 / 2048 / 16 / \text{--} / 5632$ & $1{,}391.2\mathrm{M}$ & $0.20\mathrm{M}$ & $805.3\mathrm{M}$ & $2{,}196.5\mathrm{M}$ \\
\bottomrule
\end{tabular}
\end{center}
\end{table}

\subsection{Compute and Effective-Capacity Scaling}

\begin{figure}[!htbp]
\begin{center}
\includegraphics[width=\textwidth]{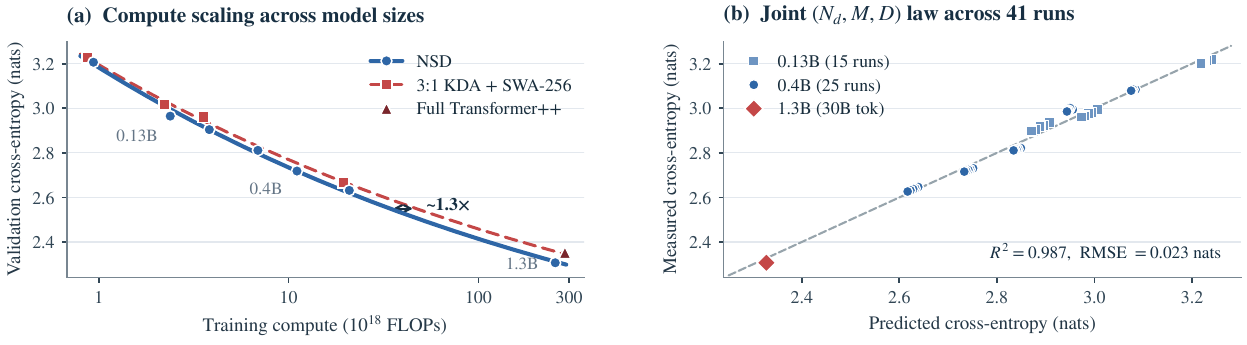}
\end{center}
\caption{\textbf{Multi-scale scaling laws.}
(a) Validation cross-entropy versus total 4K training compute for \NSD{}, $3{:}1$ KDA + SWA-256, and $1.3\mathrm{B}$ Full Transformer++.
(b) Predicted versus measured cross-entropy of the joint $(N_d, M, D)$ effective-capacity law \eqref{eq:scaling_3d} across all $41$ runs spanning $0.13\mathrm{B}$--$1.3\mathrm{B}$.}
\label{fig:scaling_laws}
\end{figure}

Complementing \cref{sec:scaling_laws}, \cref{tab:app_scaling} reports the $40$ learning-rate-decayed \NSD{} runs at $0.13\mathrm{B}$ ($15$ runs) and $0.4\mathrm{B}$ ($25$ runs), combining cosine runs with Warmup-Stable-Decay (WSD) cooldowns~\citep{hu2024minicpm}; together with the $1.3\mathrm{B}$ main run at $30.0\mathrm{B}$ tokens ($\text{PPL } 10.04$, \cref{tab:main_results}), these form the $41$ endpoints in \cref{fig:scaling_laws}(b).

\paragraph{Compute power-law fits.}
Total $4\text{K}$ training compute is $C{=}(6 N_d{+}C_{\mathrm{seq}}) D$ in $10^{18}$ FLOPs~\citep{hoffmann2022chinchilla}.
Per token, $C_{\mathrm{seq}}$ adds $12 d T$ FLOPs per full-attention layer ($T{=}4{,}096$), $12 d w$ per SWA-$256$ layer ($w{=}256$), $12 d (C_{\mathrm{chk}}{+}d_h)$ per chunkwise KDA layer ($C_{\mathrm{chk}}{=}64, d_h{=}128$), and $6 G(2R{+}2\kappa W)rV$ per paged-memory branch.
Fitting $\mathcal{L}(C){=}E + A C^{-\gamma}$ with $E{=}1.612$ across the seven Pareto-optimal \NSD{} runs gives $1.612 + 1.571\,C^{-0.1460}$ ($R^2{=}0.9971$).
Fitting only the six $0.13\mathrm{B}$--$0.4\mathrm{B}$ points predicts $1.3\mathrm{B}$ loss as $2.326$ versus the measured $2.307$ ($+0.019\text{ nats}$).
Across the four matched $3{:}1$ KDA + SWA-256 Pareto runs, the fit is $1.612 + 1.583\,C^{-0.1360}$ ($R^2{=}0.9965$), yielding about a $1.3\times$ compute advantage for \NSD{} (\cref{fig:scaling_laws}(a)).
At $1.3\mathrm{B}$, \NSD{} achieves a $1.64\times$ compute advantage over $24\mathrm{L}$ Full Transformer++.

\paragraph{Joint $(N_d, M, D)$ effective-capacity law.}
To capture how pretrained table size $M$ interacts with dense scale $N_d$ and valid tokens $D$, we model $\Mzero$ as effective parametric capacity $M_{\mathrm{eff}}$ inside a Chinchilla law:
\begin{equation}
\begin{aligned}
  \mathcal{L}(N_d, M, D) &= E + \frac{A}{\bigl(N_d + M_{\mathrm{eff}}\bigr)^{\alpha}} + \frac{B}{D^{\beta}}, \\
  M_{\mathrm{eff}}(N_d, M, D) &= \frac{\lambda\, M}{\bigl(1 + \eta\, M/N_d\bigr)\bigl(1 + \tau_0\, M/D\bigr)}.
\end{aligned}
\label{eq:scaling_3d}
\end{equation}
Fitting \eqref{eq:scaling_3d} on all $41$ runs (in billions) yields $E = 1.612$, $A = 0.343$, $B = 1.062$, $\alpha = \beta = 0.280$, $\lambda = 0.186$, $\eta = 0.272$, and $\tau_0 = 3.796$.
The fit achieves $R^2 = 0.987$ ($\mathrm{RMSE} = 0.023\text{ nats}$, \cref{fig:scaling_laws}(b)) overall, and $R^2 = 0.849$ ($\mathrm{RMSE} = 0.004\text{ nats}$) on the $32$ paired differential gains $\Delta\mathcal{L}$ relative to $\Mzero{=}0$.
Setting $\partial\mathcal{L}/\partial M{=}0$ yields the loss minimizer $M^*(N_d, D){=}\sqrt{N_d D / (\eta\tau_0)} \approx 0.98\sqrt{N_d D}$, which explains the turnover at low token budgets in \cref{fig:capacity}(b).
Along $D \approx 22 N_d$ budgets, a moderate table ($M_{0.75} \approx 1.5 N_d$) captures $75\%$ of $M_{\mathrm{eff}}(M^*)$, matching the intermediate-capacity peak in zero-shot accuracy.

\begin{table}[!htbp]
\caption{\textbf{Validation perplexity on FineWeb-Edu (4K) across pretrained table capacities and valid-token budgets at $0.13\mathrm{B}$ ($15$ \NSD{} runs) and $0.4\mathrm{B}$ ($25$ \NSD{} runs).} Columns $1.14\mathrm{B}$, $2.89\mathrm{B}$, and $4.65\mathrm{B}$ (at $0.4\mathrm{B}$) use WSD cooldowns; $4.65\mathrm{B}$ (at $0.13\mathrm{B}$), $1.84\mathrm{B}$, and $8.77\mathrm{B}$ use cosine decay. Shading indicates the default capacity. Bold and underline mark the best and second-best perplexities at each scale.}
\label{tab:app_scaling}
\begin{center}
\tabstyle
\renewcommand{\arraystretch}{1.23}
\setlength{\tabcolsep}{5.8pt}
\begin{tabular}{lccccc}
\toprule
Model / Pretrained Capacity ($M/N_d$) & $1.14\mathrm{B}$ PPL $\downarrow$ & $1.84\mathrm{B}$ PPL $\downarrow$ & $2.89\mathrm{B}$ PPL $\downarrow$ & $4.65\mathrm{B}$ PPL $\downarrow$ & $8.77\mathrm{B}$ PPL $\downarrow$ \\
\midrule
\multicolumn{6}{l}{\textit{$0.13\mathrm{B}$ Scale ($12\mathrm{L}, d{=}768$)}} \\
\midrule
$3{:}1$ KDA + SWA-256 & 25.19 & -- & 20.41 & 19.31 & -- \\
$3{:}1$ KDA + Full GQA & \textbf{24.02} & -- & 19.49 & 18.46 & -- \\
\NSD{} ($\Mzero{=}0$) & 24.99 & -- & 19.96 & 18.85 & -- \\
\NSD{} ($96\text{ MiB}$, $0.38\times$) & 24.86 & -- & 19.71 & 18.58 & -- \\
\NSD{} ($192\text{ MiB}$, $0.76\times$) & 24.79 & -- & 19.63 & 18.50 & -- \\
\rowcolor{rowhl}
\textbf{\NSD{} ($384\text{ MiB}$, $1.51\times$)} & 24.69 & -- & \underline{19.39} & \underline{18.25} & -- \\
\NSD{} ($768\text{ MiB}$, $3.02\times$) & \underline{24.59} & -- & \textbf{19.30} & \textbf{18.14} & -- \\
\midrule
\multicolumn{6}{l}{\textit{$0.4\mathrm{B}$ Scale ($24\mathrm{L}, d{=}1{,}024$)}} \\
\midrule
$3{:}1$ KDA + SWA-256 & -- & 20.10 & -- & -- & 14.40 \\
$3{:}1$ KDA + Full GQA & -- & \textbf{19.22} & -- & -- & \underline{13.90} \\
\NSD{} ($\Mzero{=}0$) & 21.85 & 19.97 & 16.80 & 15.35 & 14.11 \\
\NSD{} ($192\text{ MiB}$, $0.26\times$) & 21.85 & 20.10 & 16.73 & 15.27 & 14.02 \\
\NSD{} ($384\text{ MiB}$, $0.52\times$) & \textbf{21.66} & 19.91 & 16.68 & 15.23 & 13.98 \\
\rowcolor{rowhl}
\textbf{\NSD{} ($768\text{ MiB}$, $1.04\times$)} & \underline{21.69} & 19.84 & \textbf{16.63} & \underline{15.16} & \underline{13.90} \\
\NSD{} ($1.5\text{ GiB}$, $2.08\times$) & 21.73 & \underline{19.80} & \textbf{16.63} & \textbf{15.12} & \textbf{13.83} \\
\bottomrule
\end{tabular}
\end{center}
\end{table}

\FloatBarrier
\section{Benchmark Breakdowns and Ablations}
\label{app:benchmarks}

We evaluate zero-shot reasoning on LAMBADA~\citep{paperno2016lambada}, PIQA~\citep{bisk2020piqa}, HellaSwag~\citep{zellers2019hellaswag}, WinoGrande~\citep{sakaguchi2020winogrande}, ARC-E/C~\citep{clark2018arc}, BoolQ~\citep{clark2019boolq}, SciQ~\citep{welbl2017sciq}, OpenBookQA~\citep{mihaylov2018obqa}, and COPA~\citep{roemmele2011copa}.

\begin{table}[!htbp]
\caption{\textbf{Language modeling and zero-shot scores across pretrained table sizes.} The session-only configuration has no learned table. Shading indicates the default size. Bold and underline mark the best and second-best scores at each scale.}
\label{tab:grid_lm}
\begin{center}
\tabstyle
\renewcommand{\arraystretch}{1.23}
\setlength{\tabcolsep}{2.4pt}
\resizebox{\textwidth}{!}{%
\begin{tabular}{lcc|cc|cccccccccc|c}
\toprule
Model & Complex. & Active / Total & FW 4K & LMB. & LMB. & PIQA & Hella. & Wino. & ARC-e & ARC-c & BoolQ & SciQ & OBQA & COPA & \textbf{Avg.} \\
& & Params & ppl $\downarrow$ & ppl $\downarrow$ & acc $\uparrow$ & acc\_n $\uparrow$ & acc\_n $\uparrow$ & acc $\uparrow$ & acc\_n $\uparrow$ & acc\_n $\uparrow$ & acc $\uparrow$ & acc\_n $\uparrow$ & acc\_n $\uparrow$ & acc $\uparrow$ & $\uparrow$ \\
\midrule
\multicolumn{16}{l}{\textit{$0.13\mathrm{B}$ Scale ($12\mathrm{L}, d{=}768$, $4.65\mathrm{B}$ valid tokens)}} \\
\midrule
$3{:}1$ KDA + SWA-256 & $O(T)$ & 0.13B / 0.13B & 19.31 & 27.94 & \textbf{26.3} & \underline{63.1} & 32.6 & 50.7 & 46.5 & \underline{25.7} & 55.3 & 68.6 & \textbf{33.2} & 59.0 & 46.10 \\
$3{:}1$ KDA + Full GQA & $O(T^2)$ & 0.13B / 0.13B & 18.46 & 28.10 & 25.1 & 63.0 & 32.5 & 49.8 & 46.8 & 25.3 & 60.9 & 71.3 & 31.6 & 58.0 & 46.42 \\
\NSD{} ($\Mzero{=}0$) & $O(T)$ & 0.13B / 0.13B & 18.85 & 26.81 & 24.7 & 61.6 & 32.7 & 49.9 & 47.1 & 25.5 & 57.7 & 69.4 & 30.2 & 62.0 & 46.08 \\
\NSD{} ($96\text{ MiB}$) & $O(T)$ & 0.13B / 0.18B & 18.58 & 26.89 & 25.1 & 61.8 & 32.9 & \textbf{53.4} & \underline{48.4} & 25.1 & \textbf{61.8} & \textbf{72.8} & \underline{32.6} & 62.0 & \underline{47.57} \\
\NSD{} ($192\text{ MiB}$) & $O(T)$ & 0.13B / 0.23B & 18.50 & 25.97 & 25.2 & 62.1 & 33.1 & 49.3 & \textbf{48.5} & 25.3 & 59.5 & 71.9 & 30.4 & \underline{64.0} & 46.93 \\
\rowcolor{rowhl}
\textbf{\NSD{} ($384\text{ MiB}$)} & $O(T)$ & 0.13B / 0.33B & \underline{18.25} & \underline{23.95} & 26.1 & 63.0 & \underline{33.5} & \underline{51.1} & 47.0 & 24.8 & \underline{61.5} & 71.8 & \underline{32.6} & \textbf{69.0} & \textbf{48.04} \\
\NSD{} ($768\text{ MiB}$) & $O(T)$ & 0.13B / 0.54B & \textbf{18.14} & \textbf{23.69} & \textbf{26.3} & \textbf{63.6} & \textbf{33.6} & 49.9 & 47.1 & \textbf{26.6} & 57.3 & \underline{72.2} & 32.4 & 63.0 & 47.19 \\
\midrule
\multicolumn{16}{l}{\textit{$0.4\mathrm{B}$ Scale ($24\mathrm{L}, d{=}1{,}024$, $8.77\mathrm{B}$ valid tokens)}} \\
\midrule
$3{:}1$ KDA + SWA-256 & $O(T)$ & 0.4B / 0.4B & 14.40 & 14.18 & 32.4 & 66.3 & 40.3 & 52.3 & 52.8 & 27.9 & 59.1 & 76.9 & 32.4 & 63.0 & 50.35 \\
$3{:}1$ KDA + Full GQA & $O(T^2)$ & 0.4B / 0.4B & \underline{13.90} & 14.66 & 33.0 & 66.1 & 40.8 & \underline{53.0} & 51.5 & 27.9 & 61.3 & 75.2 & 32.0 & \underline{68.0} & 50.88 \\
\NSD{} ($\Mzero{=}0$) & $O(T)$ & 0.4B / 0.4B & 14.11 & 12.59 & 34.1 & 65.3 & 40.9 & 49.9 & 52.6 & 28.0 & \textbf{61.7} & 76.6 & 31.6 & 62.0 & 50.27 \\
\NSD{} ($192\text{ MiB}$) & $O(T)$ & 0.4B / 0.5B & 14.02 & 12.53 & 34.3 & 66.5 & \underline{41.3} & 52.6 & 52.9 & 28.5 & 58.1 & 74.0 & \textbf{34.2} & 67.0 & 50.93 \\
\NSD{} ($384\text{ MiB}$) & $O(T)$ & 0.4B / 0.6B & 13.98 & \textbf{12.15} & \textbf{34.9} & \underline{66.7} & 41.0 & \textbf{53.9} & \underline{53.3} & \underline{29.6} & \underline{61.5} & \underline{77.1} & 32.0 & \underline{68.0} & \underline{51.80} \\
\rowcolor{rowhl}
\textbf{\NSD{} ($768\text{ MiB}$)} & $O(T)$ & 0.4B / 0.8B & \underline{13.90} & \underline{12.36} & \underline{34.5} & 66.6 & 41.2 & 51.8 & \textbf{53.8} & \textbf{29.8} & 61.1 & \textbf{78.6} & \underline{34.0} & \textbf{69.0} & \textbf{52.04} \\
\NSD{} ($1.5\text{ GiB}$) & $O(T)$ & 0.4B / 1.2B & \textbf{13.83} & 12.84 & 34.1 & \textbf{67.0} & \textbf{41.5} & 52.6 & 52.2 & 29.0 & \underline{61.5} & 73.0 & 33.8 & \underline{68.0} & 51.27 \\
\bottomrule
\end{tabular}}
\end{center}
\end{table}

\begin{table}[!htbp]
\caption{\textbf{Length extrapolation across memory capacities and model scales.} RULER reports teacher-forced answer-token accuracy. The last six columns give the individual tasks at 64K. Bold and underline mark the best and second-best scores at each scale.}
\label{tab:grid_long}
\begin{center}
\tabstyle
\setlength{\tabcolsep}{1.9pt}
\begin{tabular}{lc|c|ccccc|cccccc}
\toprule
Model & Complex. & PG19-64K & \multicolumn{5}{c|}{RULER Token Acc.\ (\%) $\uparrow$} & \multicolumn{6}{c}{64K RULER Subtask Token Acc.\ (\%) $\uparrow$} \\
& & PPL $\downarrow$ & 4K & 8K & 16K & 32K & 64K & \texttt{S1} & \texttt{S2} & \texttt{MK1} & \texttt{MK2} & \texttt{MV} & \texttt{VT} \\
\midrule
\multicolumn{14}{l}{\textit{$0.4\mathrm{B}$ Scale ($8.77\mathrm{B}$ valid tokens, zero-shot extrapolation)}} \\
\midrule
$3{:}1$ KDA + SWA-256 & $O(T)$ & 77.23 & 22.6 & 17.9 & 16.5 & 17.6 & 17.1 & 14.1 & 14.4 & 16.4 & \underline{12.5} & 25.0 & 20.2 \\
$3{:}1$ KDA + Full GQA & $O(T^2)$ & \textbf{69.12} & \textbf{84.6} & \textbf{71.5} & \underline{44.4} & 26.2 & 20.2 & 21.1 & 22.7 & 16.8 & 9.0 & 28.1 & 23.5 \\
\NSD{} ($\Mzero{=}0$) & $O(T)$ & 70.71 & \underline{59.9} & \underline{56.0} & \textbf{56.5} & \textbf{53.7} & \textbf{43.4} & \textbf{73.8} & \underline{28.1} & \textbf{28.9} & \textbf{23.4} & \textbf{41.2} & \textbf{65.2} \\
\NSD{} ($192\text{ MiB}$) & $O(T)$ & 86.00 & 43.9 & 35.9 & 30.3 & 27.1 & 26.2 & 38.3 & 13.3 & 17.2 & 12.1 & \underline{31.7} & 44.5 \\
\NSD{} ($384\text{ MiB}$) & $O(T)$ & \underline{70.38} & 46.0 & 38.7 & 34.7 & 30.9 & 31.4 & 42.6 & 22.7 & 23.4 & 11.3 & 26.3 & \underline{62.2} \\
\rowcolor{rowhl}
\textbf{\NSD{} ($768\text{ MiB}$)} & $O(T)$ & 74.11 & 45.6 & 38.9 & 35.6 & 27.5 & 25.6 & 36.7 & 11.7 & 12.1 & 10.2 & 24.2 & 58.8 \\
\NSD{} ($1.5\text{ GiB}$) & $O(T)$ & 84.47 & 47.7 & 40.3 & 38.6 & \underline{39.6} & \underline{34.7} & \underline{54.7} & \textbf{30.1} & \underline{23.8} & 10.2 & 30.0 & 59.3 \\
\midrule
\multicolumn{14}{l}{\textit{$1.3\mathrm{B}$ Scale ($30.0\mathrm{B}$ valid tokens, zero-shot extrapolation)}} \\
\midrule
Full Transformer++ & $O(T^2)$ & 111.68 & \underline{87.2} & \underline{59.6} & 31.2 & 12.2 & 6.1 & 1.6 & 5.5 & 7.8 & 5.5 & 15.3 & 1.1 \\
$3{:}1$ KDA + Full GQA & $O(T^2)$ & \underline{44.99} & \textbf{94.9} & \textbf{80.0} & \underline{45.6} & \underline{28.9} & \underline{20.9} & \underline{13.3} & \underline{22.7} & \underline{16.8} & \textbf{21.5} & \underline{27.0} & \underline{24.0} \\
\rowcolor{rowhl}
\textbf{\NSD{} ($1.5\text{ GiB}$)} & $O(T)$ & \textbf{40.52} & 55.7 & 52.7 & \textbf{57.5} & \textbf{58.2} & \textbf{53.0} & \textbf{80.9} & \textbf{59.8} & \textbf{46.1} & \underline{12.9} & \textbf{59.4} & \textbf{59.1} \\
\bottomrule
\end{tabular}
\end{center}
\end{table}

\begin{table}[!htbp]
\caption{\textbf{Page geometry and target write rate after 16K adaptation ($0.4\mathrm{B}$, $2.04\mathrm{B}$ tokens).} Each group reads 64 rows per table. The $2\text{ KiB}$ row doubles total table capacity ($768\text{ MiB}$) under the fixed codebook grid, whereas the lower four rows hold total capacity fixed at $384\text{ MiB}$. PG19 and mean RULER answer-token accuracy use 64K inputs. Among the iso-capacity $384\text{ MiB}$ configurations, bold and underline mark the best and second-best scores.}
\label{tab:rates}
\centering
\tabstyle
\setlength{\tabcolsep}{11.0pt}
\begin{tabular}{rrrrrr}
\toprule
BF16 page & Pages per read & $\Mzero$ & Write target & PG19 PPL $\downarrow$ & RULER (\%) $\uparrow$ \\
\midrule
2 KiB & 8 & 768 MiB & 20\% & 95.9 & 41.3 \\
\midrule
4 KiB & 4 & 384 MiB & 10\% & 170.7 & 33.8 \\
\rowcolor{rowhl}
4 KiB & 4 & 384 MiB & 20\% & \underline{115.1} & \underline{36.7} \\
4 KiB & 4 & 384 MiB & 35\% & 125.6 & \textbf{38.2} \\
8 KiB & 2 & 384 MiB & 20\% & \textbf{104.1} & 22.4 \\
\bottomrule
\end{tabular}
\end{table}

\FloatBarrier
\section{Hyperparameters and Inference Analysis}
\label{app:hparams}

\begin{table}[!htbp]
\caption{\textbf{Model and optimization hyperparameters for the main suites.} All runs use vocabulary size $49{,}152$, seed $42$, AdamW~\citep{loshchilov2019adamw} ($\beta_1{=}0.9, \beta_2{=}0.95$, weight decay $0.1$, gradient clipping $1.0$), cosine decay to $0.1\times$ peak LR, and a $1.5\times$ LR multiplier on $\Mzero$. The $2.04\mathrm{B}$-token $0.4\mathrm{B}$ ablations (\cref{tab:recurrent,tab:rates}) use $2{,}100$ 4K steps ($100$ warmup, $384\text{ MiB}$ default) followed by $200$ 16K steps (batch $64$, peak LR $1.5{\times}10^{-4}$).}
\label{tab:app_hparams}
\begin{center}
\tabstyle
\setlength{\tabcolsep}{6.0pt}
\begin{tabular}{lccc}
\toprule
Hyperparameter & $0.13\mathrm{B}$ Main ($4.65\mathrm{B}$) & $0.4\mathrm{B}$ Main ($8.77\mathrm{B}$) & $1.3\mathrm{B}$ Main ($30.0\mathrm{B}$) \\
\midrule
Total Layers / \NSD{} Layers & $12$ / $3$ ($3{:}1$) & $24$ / $6$ ($3{:}1$) & $24$ / $6$ ($3{:}1$) \\
Model Width $d$ / Heads $H$ ($H_{\mathrm{kv}}$) & $768$ / $6$ ($2$) & $1{,}024$ / $8$ ($2$) & $2{,}048$ / $16$ ($4$) \\
SwiGLU Feed-Forward Width $d_{\mathrm{ff}}$ & $2{,}048$ & $2{,}816$ & $5{,}632$ \\
Memory Geometry ($G, k_1{\times}k_2, r, V$) & $(4, 64{\times}128, 16, 128)$ & $(4, 64{\times}128, 16, 128)$ & $(4, 128{\times}128, 16, 128)$ \\
Write / Read Pages per Group ($W, R$) & $(4, 4)$ & $(4, 4)$ & $(4, 4)$ \\
Default Table Capacity (Sweep) & $384\text{ MiB}$ ($0$--$768$) & $768\text{ MiB}$ ($0$--$1{,}536$) & $1{,}536\text{ MiB}$ \\
Target Write Rate $\kappa$ & $0.20$ ($\eta_\tau{=}0.1$) & $0.20$ ($\eta_\tau{=}0.1$) & $0.20$ ($\eta_\tau{=}0.1$) \\
4K Steps / Valid Tokens (Batch $256$) & $5{,}300$ / $4.65\mathrm{B}$ & $10{,}000$ / $8.77\mathrm{B}$ & $34{,}200$ / $30.0\mathrm{B}$ \\
4K Peak Learning Rate / Warmup Steps & $8{\times}10^{-4}$ / $150$ & $6{\times}10^{-4}$ / $250$ & $4{\times}10^{-4}$ / $700$ \\
\bottomrule
\end{tabular}
\end{center}
\end{table}

\paragraph{Evaluation and systems protocols.}
\begin{itemize}\setlength{\itemsep}{2pt}\setlength{\parskip}{0pt}
  \item \textbf{Valid tokens.} Valid tokens count non-ignored next-token targets excluding padding and masked cross-document boundaries ($\approx 83.6\%$ of packed slots).
  \item \textbf{Long-context retrieval (RULER).} We evaluate six official RULER subtasks (\texttt{niah\_single\_1}, \texttt{niah\_single\_2}, \texttt{niah\_multikey\_1}, \texttt{niah\_multikey\_2}, \texttt{niah\_multivalue}, and \texttt{vt})~\citep{hsieh2024ruler}, averaging teacher-forced answer-token accuracy over $32$ examples per task ($192$ per length) from $4\text{K}$ to $64\text{K}$. Streaming evaluations from $128\text{K}$ to $10\mathrm{M}$ run in BF16 with FP32 cross-block state in $16\text{K}$ blocks on a single GPU ($32$ examples per length through $2\mathrm{M}$ and $16$ at $4\mathrm{M}$ and $10\mathrm{M}$).
  \item \textbf{Batched prefill (\cref{fig:comp_1m}(a)).} We time a 24-layer BF16 forward pass on a single GPU using random token IDs, $16\text{K}$ blocks, and batch size $B{=}8$, excluding generation. Throughput divides total prompt tokens by synchronized wall time, and peak memory records PyTorch allocation with all states GPU-resident. Attention baselines use a tiled Triton kernel with a preallocated KV cache. The $384\text{ MiB}$ \NSD{} configuration uses a Triton~\citep{tillet2019triton} WY kernel with FP32 cross-block state and a fixed $20\%$ per-chunk write rate matching $\kappa{=}0.20$. At $1\mathrm{M}$ tokens per prompt, \NSD{} completes the batch in $81.6\text{ s}$ versus $513.8\text{ s}$ for KDA + Full GQA, with peak allocations of $32.4$ and $111.6\text{ GiB}$, respectively.
\end{itemize}

\subsection{State and KV-Cache Size}
\label{app:state_storage}

For $B$ prompts of $T$ tokens each, the state and KV-cache size in \cref{fig:comp_1m}(b) is
\[
  S(B,T)=B\bigl(2048\,L_a T+2^{20}L_k+4N_s\bigr)
  \quad\text{bytes}.
\]
Each of the $L_a$ attention layers stores four BF16 KV heads of width $128$ ($2{\times}4{\times}128{\times}2$ bytes/token). Each of the $L_k$ KDA layers retains $16$ FP32 matrices of shape $128{\times}128$ ($1\text{ MiB}$/layer), and $N_s$ counts FP32 session entries per request. Shared parameters, short convolution histories, and temporary buffers are excluded.

Transformer++ uses $(L_a,L_k){=}(24,0)$ and KDA + Full GQA uses $(6,18)$, both with $N_s{=}0$. The prefill variant of \NSD{} uses $(0,24)$, including local KDA in its six memory layers, with $N_s{=}6{\times}4{\times}4096{\times}16{\times}128$ entries ($768\text{ MiB}$/request), totaling $8{\times}(768+24)\text{ MiB}$ at $B{=}8$ ($1\mathrm{M}{=}2^{20}$ tokens).

\subsection{Decoding with Host-Resident Session Memory}
\label{app:host_decode}

\begin{table}[!htbp]
\centering
\caption{\textbf{Steady-state decoding after 4K tokens ($1.3\mathrm{B}$).} Relative throughput uses the GPU-resident baseline at each batch size.}
\label{tab:host_decode}
\tabstyle
\setlength{\tabcolsep}{9.0pt}
\begin{tabular}{clrrrrr}
\toprule
Batch & $\DeltaS_t$ location & Peak GPU (GiB) & Tokens/s & Rel. throughput & P95 (ms) & Write rate \\
\midrule
1 & GPU       & 7.18 & 182.4 & $100\%$ & 5.506 & $46.9\%$ \\
\rowcolor{rowhl}
1 & \textbf{Host DRAM} & 4.18 & 181.2 & $99.4\%$ & 5.541 & $46.9\%$ \\
\midrule
8 & GPU       & 28.35 & 1,218.7 & $100\%$ & 6.573 & $32.1\%$ \\
\rowcolor{rowhl}
8 & \textbf{Host DRAM} & 4.35 & 1,177.8 & $96.6\%$ & 6.827 & $32.1\%$ \\
\bottomrule
\end{tabular}
\end{table}

\paragraph{Setup and measurement.}
Both placements run on the same PCIe 5.0 $\times16$ GPU.
The shared BF16 table $\Mzero$ ($1.5\text{ GiB}$) remains on the GPU, while each FP32 session table occupies $3\text{ GiB}$ ($8\text{ KiB}$/page), freeing $24\text{ GiB}$ at $B{=}8$.
Prompts embed a seven-digit target in FineWeb-Edu prose or repeated sentences.
We interleave three runs per placement from the same prefill snapshot, warming up for 32 steps and timing 256 greedy steps with CUDA Graphs across all 24 layers.
We report median aggregate throughput from synchronized wall time, P95 step latency from pooled CUDA events, and peak PyTorch allocation during decoding, excluding prefill and initial transfer.

\subsection{Host Traffic During Decoding}
\label{app:host_traffic}

Consider GPU decoding with either the full KV cache or the full session table residing in host memory, while weights, $\Mzero$, and dense recurrent states remain on the GPU.
Each attention layer with four BF16 KV heads of width $128$ reads $D_{\mathrm{KV}}=2048 L_a T$ bytes and appends $2048 L_a$ bytes per generated token across $T$ cached tokens.

For \NSD{}, each of six memory layers has four groups; each group reads four FP32 pages ($s{=}8192$ bytes) and, on an active write (rate $p$), reads and updates four additional pages:
\[
 D_{\mathrm{read}}=96s(1+p),\qquad D_{\mathrm{write}}=96sp.
\]
At $1\mathrm{M}$ cached tokens, attention reads $12\text{ GiB}$ per generated token for the hybrid ($L_a{=}6$) and $48\text{ GiB}$ for Transformer++ ($L_a{=}24$).
At the measured eight-session write rate $p{=}0.321$, \NSD{} transfers $0.99\text{ MiB}$ read and $0.24\text{ MiB}$ written per token.
For sustained host-to-device bandwidth $W$, link-limited throughput is $W/D_{\mathrm{read}}$.

\end{document}